\pdfoutput=1
\documentclass{article}

\usepackage{microtype}
\usepackage{graphicx}
\usepackage{float}
\usepackage{subcaption}
\usepackage{booktabs}
\usepackage{multirow}
\usepackage{xcolor}
\usepackage{colortbl}
\definecolor{mixblue}{HTML}{1F77B4}
\definecolor{loopred}{HTML}{D62728}
\usepackage{enumitem}
\usepackage{hyperref}

\usepackage[preprint]{icml2027}
\makeatletter
\renewcommand{\Notice@String}{\textit{Preprint. December 2, 2026.}}
\makeatother
\hypersetup{pdfsubject={}}

\usepackage{amsmath}
\usepackage{amssymb}
\usepackage{mathtools}
\usepackage{amsthm}
\usepackage{bm}
\usepackage[capitalize,noabbrev]{cleveref}

\theoremstyle{plain}

\theoremstyle{remark}

\DeclareMathOperator*{\softmax}{softmax}
\DeclareMathOperator{\RMSNorm}{RMSNorm}
\DeclareMathOperator{\SiLU}{SiLU}
\newcommand{\h}{\bm{h}}
\newcommand{\pmix}{p_{\mathrm{mix}}}
\newcommand{\Lmix}{\mathcal{L}_{\mathrm{mix}}}

\icmltitlerunning{Loop Deeper or Branch Wider?}

\begin{document}

\twocolumn[
  \icmltitle{Loop Deeper or Branch Wider?\\
    Final-Loop Mixtures for Looped Language Models}

  \icmlsetsymbol{equal}{*}

  \begin{icmlauthorlist}
    \icmlauthor{Jonathan Williams}{inst}
    \icmlauthor{Wenhao Chai}{inst}
    \icmlauthor{Esin Tureci}{inst}
    \icmlauthor{Karthik R. Narasimhan}{inst}
  \end{icmlauthorlist}

  \icmlaffiliation{inst}{Princeton University}
  \icmlcorrespondingauthor{Jonathan Williams}{jw4199@princeton.edu}

  \icmlkeywords{Looped Language Models, Recurrent Depth, Mixture Models}

  \vskip 0.3in
]

\printAffiliationsAndNotice{}

\begin{abstract}
Looped language models reuse one block of layers several times per token, thus the usual way to give them more compute is running another loop.
Unfortunately, each extra loop helps less as models get deeper. Going from two to three loops lowers perplexity by 4.9\% in our 150M-parameter model but by only 1.1\% at 500M.
We ask whether this compute is better spent branching wider than looping deeper.
Our \emph{final-loop mixture} runs the last loop twice in parallel, from the usual hidden state and from a learned offset of it, and mixes the two next-token predictions with a learned gate.
A mixture with $L$ loops costs as much to train per token as a plain model with $L+1$ loops, so we compare the two directly, trained on the same 10B tokens of FineWeb-Edu.
Across models with 150M to 500M parameters, the mixture is better in 5 of 6 in-distribution and all 6 out-of-distribution settings, and its lead grows with depth.
In a control at 150M and 250M, it also beats a plain $(L+1)$-loop model grown from the same checkpoint with the same weight on its final prediction.
Because its two branches run side by side, the mixture needs 14--29\% less time per generated token than the deeper model at batch size one, with the same key-value cache.
The mixture's gains come mostly from rare, hard-to-predict words, which lifts accuracy on language-modeling and cloze benchmarks.
\end{abstract}

\section{Introduction}
\label{sec:intro}

Looped language models (Loop LMs) iterate one block of transformer layers multiple times before generating each token \citep{dehghani2019universal,geiping2025scaling,zhu2025scaling}. Therefore, in addition to parameters and data, they can be scaled by increasing loop count \citep{saunshi2025reasoning}.
We study the classical model-loop setting of Huginn and Ouro, in which the whole block is repeated \citep{geiping2025scaling,zhu2025scaling}.

Suppose a practitioner wants to use additional compute to improve the performance of a Loop LM. The usual choice is running another loop, but every loop is another full pass through the block, and a repeated pass is worth less than fresh depth \citep{schwethelm2026much}.
In our models, going from two to three loops lowers held-out perplexity by 4.89\% at 150M parameters but by only 1.05\% at 500M parameters.

\begin{figure*}[t]
  \centering
  \includegraphics[width=\textwidth]{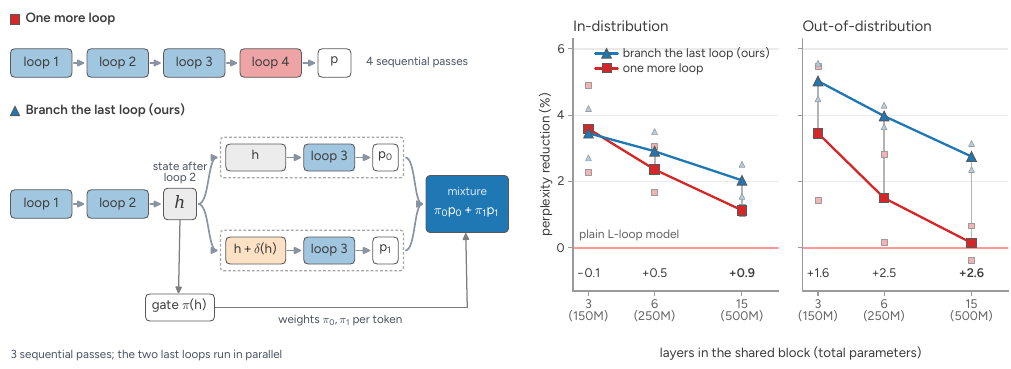}
  \caption{\textbf{Branching the last loop beats adding a loop, more so in deeper models.}
  \emph{Left:} two ways to spend one more loop of compute, shown for $L=3$.
  A plain looped model adds a fourth loop (top).
  The final-loop mixture (bottom) instead runs the last loop twice in parallel, from the state $h$ and from a learned offset $h+\delta(h)$, and mixes the two next-token predictions with per-token weights from a gate $\pi(h)$.
  \emph{Right:} perplexity reduction over the plain $L$-loop model at 10B tokens from one more loop (red) or from branching its last loop (blue), as the shared block gets deeper.
  Both options cost the same training compute.
  Lines average the two starting depths, $L=2$ and $L=3$; faint dots show each.
  Grey connectors and the numbers under each panel give the gap between the two (points).}
  \label{fig:teaser}
\end{figure*}

There is another way to spend the compute. Instead of running the block once more in sequence, run its last pass several times side by side and combine the predictions.
A Loop LM has a natural place to branch - a token's hidden state before the last loop. The last loop is a full pass through the transformer block, and it is trained to map the state it receives into a next-token prediction. Thus, if we shift a copy of that input state by a small learned offset, the last loop still gives a sensible prediction, just a different one. We therefore ask whether a looped model should spend extra compute looping deeper or branching wider.

Our \emph{final-loop mixture} runs the first $L-1$ loops once and then the last loop $K$ times in parallel, from the plain state and from $K-1$ learned offsets of it (\cref{fig:teaser}).
A learned gate mixes the $K$ next-token distributions. 
We learn this mixture directly so training optimizes exactly the prediction the model makes at inference. 
We pretrain looped language models with 150M to 500M parameters on 10B tokens of FineWeb-Edu \citep{penedo2024fineweb}. 
We settle the design at 150M and then scale up by deepening the looped block.

With our default of $K=2$ branches, an $L$-loop mixture costs as much to train per token as a plain $(L+1)$-loop model.
Our main comparison is therefore between these two models trained on the same tokens, and it interrogates our central question: how should a looped model spend one more loop's worth of compute?
We measure perplexity on held-out FineWeb-Edu text (in-distribution, ID) and on 11 other corpora (out-of-distribution, OOD), and report four findings.
\newpage
\begin{enumerate}[leftmargin=*,topsep=2pt,itemsep=2pt,parsep=0pt]
  \item \textbf{Branching beats adding a loop.}
  At the same 10B training tokens, the $L$-loop mixture beats the plain $(L+1)$-loop model in 5 of 6 ID and all 6 OOD settings, and its lead grows with depth. Against a plain 3-loop model, the 2-loop mixture goes from 0.73\% worse in ID perplexity at 150M to 1.48\% better at 500M (\cref{fig:teaser}, right; \cref{sec:scaling-loop}).
  At 150M and 250M, it also beats a plain $(L+1)$-loop model grown from the mixture's own starting checkpoint with the same weight on its final prediction.
  \item \textbf{Branching also generates faster.}
  The branches run side by side, so the mixture applies the block one fewer time in sequence and needs 14--29\% less time per generated token than the plain $(L+1)$-loop model at batch size one, with the same key-value cache (\cref{sec:scaling-speed}).
  \item \textbf{Every part of the design matters.}
  At 150M and 250M, the full mixture beats every ablated variant in 47 of 48 comparisons, and frozen random offsets lose to the plain model.
  Branching right before the last loop beats branching earlier or at the readout (\cref{sec:design}).
  \item \textbf{The gains come from hard tokens.}
  At the same tokens, the mixture also improves on the plain $L$-loop model in all nine settings, mostly on hard and rare tokens, where it is more confident rather than more spread out (\cref{sec:analysis}).
  This lifts language-modeling and cloze accuracy, including LAMBADA in all nine settings, while knowledge and reasoning QA barely moves.
\end{enumerate}

\section{Looped Language Models}
\label{sec:background}

A looped language model has one block $f_\theta$ of $n$ transformer layers and applies it $L$ times to every position \citep{dehghani2019universal,zhu2025scaling}.
Let $\bm{e}$ be a token's input embedding and $\h^{(l)}$ its state after loop $l$.
As in \citet{geiping2025scaling}, every loop after the first reads the previous state with the embedding added back:
\begin{equation}
  \h^{(1)} = f_\theta(\bm{e}), \qquad
  \h^{(l)} = f_\theta\big(\h^{(l-1)} + \bm{e}\big) \;\; (l \ge 2) .
  \label{eq:loop}
\end{equation}
The block attends causally over the sequence.
After every loop, a shared final norm and the tied embedding matrix $E$ give a next-token distribution $p^{(l)} = \softmax\big(E \RMSNorm(\h^{(l)})\big)$.
Training uses all $L$ predictions and weights later loops more:
\begin{equation}
  \mathcal{L} = \sum_{l=1}^{L} w_l\, \ell^{(l)}, \qquad
  w_l = \frac{2l}{L(L+1)} ,
  \label{eq:progressive}
\end{equation}
where $\ell^{(l)} = -\log p^{(l)}(x_{t+1} \mid x_{\le t})$, averaged over positions.
We use these progressive weights in every experiment.
They follow the convention of RLTT \citep{williams2026prioritize}, which weights the predictions of a looped model's loops in proportion to the loop index, so that the later, more refined loops count more.
In our early experiments, they also gave a better final loop than uniform weights in all eight settings we tried (\cref{tab:weighting} in \cref{app:details}).

\paragraph{Model loops and layer loops.}

We study the standard model-loop pattern which repeats the full block of transformer layers rather than layer-loop designs, such as Loopie \citep{gao2026loop}, that repeat each layer before moving to next.
We focus on the model-loop setting for two reasons. Firstly, our method only works in the model-loop setting.
In model-loop, every loop is a full pass through the block, and the progressive loss (\cref{eq:progressive}) trains the readout after each loop to predict the next token. The last loop is thus a trained map from a state to a valid next-token distribution.
Our mixture runs this map from the plain state and from offset copies of it, and the gate combines the resulting distributions.
A layer loop has no such map. The only step that ends in a prediction is the last repetition of the final layer - a single layer applied to a state never trained to predict the next token. We therefore leave layer loops to future work. Secondly, model loops match how recent looped language models are built, which repeat multi-layer blocks rather than single layers. Dory loops a 40-layer middle block \citep{fishman2026dory}, and Inkling 2 Mini runs the middle 12 of its 24 layers three times \citep{tml2026inkling}.

\section{Final-Loop Mixtures}
\label{sec:method}

\subsection{Branching the last loop}
\label{sec:method-branch}

The final-loop mixture runs loops $1, \dots, L-1$ once, as in \cref{eq:loop}, and then runs the last loop from $K$ starting points, the \emph{branches} (\cref{fig:teaser}, left).
Let $\h = \h^{(L-1)}$ be the state before the last loop and $\bm{u} = \RMSNorm(\h)$ a normalized copy with its own gain.
Branch $k$ starts from a shifted copy of $\h$,
\begin{equation}
  \h_k = \h + \bm{\delta}_k(\h), \qquad
  \bm{\delta}_k(\h) = W_{\mathrm{out},k} \SiLU(W_{\mathrm{in}} \bm{u}) ,
  \label{eq:branch}
\end{equation}
where the first layer $W_{\mathrm{in}}$ is shared by all offsets.
Branch $0$ has no offset, $\bm{\delta}_0 = \bm{0}$, so it runs the last loop from the unshifted state.
Every branch runs the shared last loop and the shared readout, and a gate $\bm{\pi}(\h) = \softmax(W_g \bm{u} + \bm{b}_g)$ mixes the results:
\begin{equation}
  \begin{gathered}
    p_k = \softmax\big(E \RMSNorm(f_\theta(\h_k + \bm{e}))\big), \\
    \pmix(y \mid x_{\le t}) = \textstyle\sum_{k=0}^{K-1} \pi_k(\h)\, p_k(y \mid x_{\le t}) .
  \end{gathered}
  \label{eq:mix}
\end{equation}
Each branch attends only to its own earlier states, and all branches share loops $1, \dots, L-1$.
The mixture is thus an ordinary causal language model, normalized and scored like any other.
Training replaces the last term of \cref{eq:progressive} by the mixture's log-loss $\Lmix = -\log \pmix(x_{t+1} \mid x_{\le t})$, the usual loss of a gated mixture \citep{jacobs1991adaptive,bishop1994mixture}. No branch, even the plain one, has its own loss.

$\Lmix$ is a smooth version of the best-of-$K$ loss used to train multiple hypotheses \citep{guzmanrivera2012multiple}, with the gate's weights in place of a hard choice.
Its gradient trains each branch mostly on the tokens it predicts best, so the branches can specialize (\cref{app:derivation}).

\Cref{app:details} gives the initialization and training details of the offsets and the gate, and \cref{sec:design} tests the main design choices.

\subsection{Cost}
\label{sec:method-cost}

We count matrix-multiply FLOPs and charge every loop pass and readout in full (\cref{app:flops}).
In training, a mixture runs $L-1+K$ loop passes and readouts per token, plus the small offset network and gate.
With $K = 2$ this is equivalent to the work of a plain $(L+1)$-loop model, so branching the last loop and adding a loop are two ways to spend the same training compute.
At test time the mixture reads out $K$ times, so with $K = 2$ it needs more inference FLOPs than the plain $(L+1)$-loop model: 18--23\% more at 150M, 10--13\% at 250M, and 4--6\% at 500M where the block is large relative to the readout.
The branches run in parallel as one batch, so the sequential path stays at $L$ loops. \cref{sec:scaling-speed} measures what this means for generation speed.

\section{Experimental Setup}
\label{sec:setup}
\begin{figure*}[t]
\centering
\includegraphics[width=\textwidth]{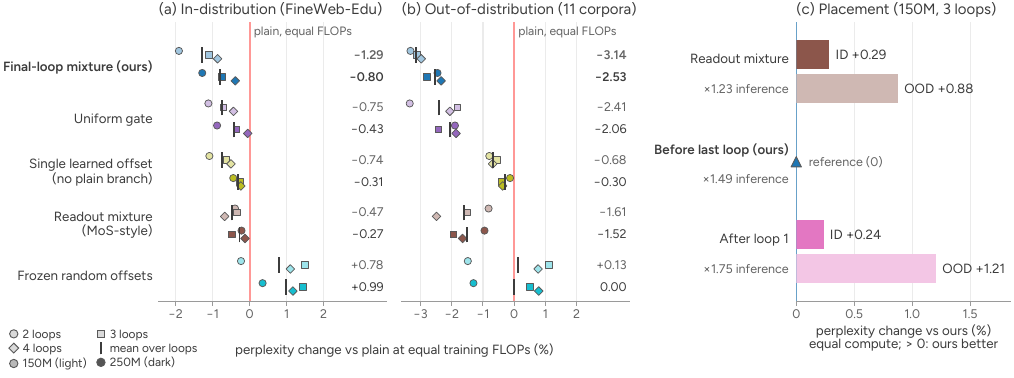}
\caption{\textbf{Every component matters at both sizes, and branching right before the last loop is the best placement.}
(a,\,b)~Change vs.\ plain at equal training FLOPs, at 150M (upper, light) and 250M (lower, dark); negative = variant better.
(c)~Branch placement at 150M, each vs.\ ours at equal compute; positive = ours better.}
\label{fig:design150}
\end{figure*}

\paragraph{Models and training.}
All models loop one block of pre-norm transformer layers \citep{vaswani2017attention} of width 1536, with a 1024-token context (\cref{app:details}).
Three presets differ only in depth: 150M (3 layers), 250M (6 layers) and 500M (15 layers), each trained with $L = 2$, 3 and 4 loops.
As in Huginn and Ouro, the whole block is looped \citep{geiping2025scaling,zhu2025scaling}.
All models train on FineWeb-Edu \citep{penedo2024fineweb} with AdamW \citep{loshchilov2019decoupled} and a cosine learning-rate schedule, and no training sequence is seen twice.
Each plain model trains from scratch for 10B tokens, and each mixture starts from its plain model's 2B-token checkpoint, keeps its optimizer state and schedule, and trains to 10B tokens on the same data in the same order.

\paragraph{Comparisons.}
Our main comparison, \emph{add a loop}, sets an $L$-loop mixture against a plain $(L+1)$-loop model trained from scratch on the same 10B tokens, for $L = 2$ and 3.
The two cost the same training FLOPs per token (\cref{sec:method-cost}).
\emph{Same tokens} compares a mixture with the plain $L$-loop model at 10B tokens, so it measures what the mixture adds for a fixed amount of data.
\emph{Equal training FLOPs} compares it with the plain $L$-loop model trained on more tokens until its training FLOPs match the mixture's \citep{kaplan2020scaling,hoffmann2022training}, 12.0B to 14.0B tokens at $K = 2$.
Because of our compute budget, we obtain this reference by continuing the plain run past 10B tokens at the final learning rate of its cosine schedule.

\paragraph{Evaluation.}
ID perplexity is measured on 250M held-out FineWeb-Edu tokens.
OOD perplexity is the exponentiated mean loss over 11 corpora, weighted equally, that cover Wikipedia and web text, mathematics, Python code, science, news, law, biomedicine and multilingual text (\cref{app:ood}).
We report a model's perplexity change relative to its reference; negative values mean the model is better.
For downstream accuracy we run 10 benchmarks with lm-evaluation-harness \citep{gao2023framework}, all zero-shot except OpenBookQA (five examples), and split them into two groups loosely modelled on GPT-3's task categories \citep{brown2020language}.
The language-modelling and cloze group is LAMBADA \citep{paperno2016lambada}, CBT common nouns \citep{hill2016goldilocks}, HellaSwag \citep{zellers2019hellaswag}, BLiMP \citep{warstadt2020blimp} and SWAG \citep{zellers2018swag}.
The knowledge and reasoning group is ARC-Easy \citep{clark2018think}, PIQA \citep{bisk2020piqa}, Social IQa \citep{sap2019social}, RACE \citep{lai2017race} and OpenBookQA \citep{mihaylov2018suit}.

\section{Designing the Mixture}
\label{sec:design}

We test each part of the mixture at 150M and at 250M (but not at 500M because of compute constraints), and we choose where to branch at 150M where runs are cheapest.
Every variant has $K = 2$ branches (the single-offset control has one) and is compared with the plain model at equal training FLOPs (\cref{fig:design150} and \cref{app:controls}).

\subsection{Every component matters}
\label{sec:design-components}

Across both sizes and all three loop counts, the full mixture beats every control in 47 of 48 equal-FLOP comparisons, and in all 24 at 250M.
The one exception is a 0.02-point OOD tie with the uniform gate at 150M and two loops (\cref{fig:design150}a,b).

\paragraph{The offsets must be learned.}
Freezing the offset network at its random initialization turns the second branch into a fixed random shift of the state, which tests whether any perturbation of the state would do.
These frozen offsets lose to the plain model in ID perplexity at both sizes, by 0.78\% at 150M and 0.99\% at 250M on average, and at three and four loops they lose in ID and OOD alike.

\paragraph{Mixing and the gate matter.}
A single learned offset with no mixture adds as many parameters as the mixture, 4.7M, at almost no extra cost.
Even so, at equal FLOPs it keeps only 57\% of the mixture's ID gain at 150M and 39\% at 250M, and 22\% and 12\% of its OOD gain.
Fixing the gate at $1/2$ keeps 53--58\% of the ID gain and 77--81\% of the OOD gain, so a learned, context-dependent gate is worth about half of the ID benefit.

\paragraph{Rerunning the last loop matters.}
The readout mixture applies the same offset network and gate after the last loop, as in a mixture of softmaxes \citep{yang2018breaking}.
At both sizes it keeps about a third of the mixture's equal-FLOP ID gain and half or more of its OOD gain.
Most of the benefit thus comes from rerunning the last loop from a new starting point, not from a second output distribution.

\subsection{Where to branch}
\label{sec:design-placement}

We choose where the branches split at 150M, using 3-loop models.
Everything after the split runs once per branch, and we compare three split points: after loop 1, so that each branch reruns loops 2 and 3; before loop 3, so that each branch reruns only the last loop (ours); and after loop 3, so that the branches share all three loops and only the readout is repeated (the readout mixture of \cref{sec:design-components}).
A later split costs less, so we compare each alternative with ours at equal training compute.

Branching right before the last loop wins both head-to-heads (\cref{fig:design150}c).
Branching after loop 1 is worse by 0.24\% in ID and 1.21\% in OOD perplexity, and it costs 1.75 times the inference FLOPs of the plain model, against 1.49 times for ours.
The readout mixture is worse by 0.29\% and 0.88\%.
With $K = 3$ or 4 the cheaper readout mixture wins the ID head-to-head (\cref{app:controls}), but at $K = 2$ ours is better.

\paragraph{How many branches.}

More branches give larger same-token gains but smaller equal-FLOP ID gains. At 150M, for example, going from $K = 2$ to $K = 4$ raises the same-token ID gain from 3.00\% to 5.16\% but lowers the equal-FLOP ID gain from 1.29\% to 0.87\%. Out of distribution, more branches still help at equal FLOPs.
We choose $K = 2$ as it incurs the lowest inference cost, gives the largest equal-FLOP gain in distribution, and still improves out-of-distribution perplexity at equal FLOPs at every size.
\section{Scaling Up: Branching Beats Looping}
\label{sec:scaling}

We now deepen the block from 3 to 6 and 15 layers at width 1536 (\cref{tab:main}).

\begin{table*}[t]
\centering
\caption{\textbf{At the same 10B tokens, the $L$-loop $K{=}2$ mixture beats the plain model with one more loop in 11 of 12 comparisons, and the plain $L$-loop model in every cell.} \emph{Plain} and \emph{Mixture}: ID perplexity of the plain and the mixture $L$-loop models at 10B tokens; the other columns give perplexity change in \% (negative = mixture better). \emph{Mean} rows average over $L$ ($L = 2, 3$ for add a loop; no 5-loop plain model was trained). \emph{Equal FLOPs}: plain run continued to match FLOPs (\cref{sec:setup}). Blue: the mixture is better, darker for a larger gain; red: the plain model is better; white: within 0.05\%.}
\label{tab:main}
\small
\setlength{\tabcolsep}{6pt}
\begin{tabular}{@{}llrrrrrrrr@{}}
\toprule
 & & \multicolumn{2}{c}{ID perplexity (10B)} & \multicolumn{2}{c}{Add a loop} & \multicolumn{2}{c}{Same tokens} & \multicolumn{2}{c}{Equal FLOPs} \\
\cmidrule(lr){3-4} \cmidrule(lr){5-6} \cmidrule(lr){7-8} \cmidrule(l){9-10}
Model & $L$ & Plain & Mixture & ID \% & OOD \% & ID \% & OOD \% & ID \% & OOD \% \\
\midrule
150M & 2 & 27.07 & 25.93 & \cellcolor{loopred!18!white}$+$0.73 & \cellcolor{mixblue!9!white}$-$0.10 & \cellcolor{mixblue!43!white}$-$4.20 & \cellcolor{mixblue!50!white}$-$5.57 & \cellcolor{mixblue!24!white}$-$1.91 & \cellcolor{mixblue!36!white}$-$3.32 \\
 & 3 & 25.74 & 25.04 & \cellcolor{mixblue!12!white}$-$0.44 & \cellcolor{mixblue!34!white}$-$3.10 & \cellcolor{mixblue!31!white}$-$2.71 & \cellcolor{mixblue!46!white}$-$4.50 & \cellcolor{mixblue!17!white}$-$1.09 & \cellcolor{mixblue!34!white}$-$3.12 \\
 & 4 & 25.15 & 24.63 & -- & -- & \cellcolor{mixblue!26!white}$-$2.09 & \cellcolor{mixblue!40!white}$-$3.81 & \cellcolor{mixblue!15!white}$-$0.86 & \cellcolor{mixblue!33!white}$-$2.98 \\
\addlinespace[1pt]
 & \emph{mean} &  &  & \cellcolor{loopred!18!white}$+$0.15 & \cellcolor{mixblue!21!white}$-$1.60 & \cellcolor{mixblue!33!white}$-$3.00 & \cellcolor{mixblue!47!white}$-$4.63 & \cellcolor{mixblue!19!white}$-$1.29 & \cellcolor{mixblue!34!white}$-$3.14 \\
\midrule
250M & 2 & 22.58 & 21.79 & \cellcolor{mixblue!12!white}$-$0.46 & \cellcolor{mixblue!43!white}$-$4.13 & \cellcolor{mixblue!37!white}$-$3.51 & \cellcolor{mixblue!44!white}$-$4.30 & \cellcolor{mixblue!19!white}$-$1.28 & \cellcolor{mixblue!29!white}$-$2.46 \\
 & 3 & 21.89 & 21.39 & \cellcolor{mixblue!14!white}$-$0.66 & \cellcolor{mixblue!15!white}$-$0.85 & \cellcolor{mixblue!28!white}$-$2.32 & \cellcolor{mixblue!39!white}$-$3.65 & \cellcolor{mixblue!14!white}$-$0.75 & \cellcolor{mixblue!31!white}$-$2.79 \\
 & 4 & 21.53 & 21.17 & -- & -- & \cellcolor{mixblue!22!white}$-$1.67 & \cellcolor{mixblue!37!white}$-$3.39 & \cellcolor{mixblue!11!white}$-$0.39 & \cellcolor{mixblue!28!white}$-$2.34 \\
\addlinespace[1pt]
 & \emph{mean} &  &  & \cellcolor{mixblue!13!white}$-$0.56 & \cellcolor{mixblue!29!white}$-$2.49 & \cellcolor{mixblue!29!white}$-$2.50 & \cellcolor{mixblue!40!white}$-$3.78 & \cellcolor{mixblue!15!white}$-$0.80 & \cellcolor{mixblue!29!white}$-$2.53 \\
\midrule
500M & 2 & 18.58 & 18.11 & \cellcolor{mixblue!20!white}$-$1.48 & \cellcolor{mixblue!37!white}$-$3.50 & \cellcolor{mixblue!29!white}$-$2.52 & \cellcolor{mixblue!34!white}$-$3.15 & \cellcolor{mixblue!10!white}$-$0.22 & \cellcolor{mixblue!15!white}$-$0.89 \\
 & 3 & 18.39 & 18.10 & \cellcolor{mixblue!11!white}$-$0.34 & \cellcolor{mixblue!22!white}$-$1.71 & \cellcolor{mixblue!21!white}$-$1.55 & \cellcolor{mixblue!28!white}$-$2.36 & \cellcolor{loopred!18!white}$+$0.10 & \cellcolor{mixblue!10!white}$-$0.21 \\
 & 4 & 18.16 & 17.94 & -- & -- & \cellcolor{mixblue!18!white}$-$1.23 & \cellcolor{mixblue!24!white}$-$1.96 & \cellcolor{loopred!18!white}$+$0.09 & \cellcolor{mixblue!14!white}$-$0.69 \\
\addlinespace[1pt]
 & \emph{mean} &  &  & \cellcolor{mixblue!16!white}$-$0.91 & \cellcolor{mixblue!30!white}$-$2.61 & \cellcolor{mixblue!23!white}$-$1.77 & \cellcolor{mixblue!29!white}$-$2.49 & $-$0.01 & \cellcolor{mixblue!13!white}$-$0.60 \\
\bottomrule
\end{tabular}
\end{table*}

\subsection{Branching beats adding a loop}
\label{sec:scaling-loop}

At the same 10B training tokens, the $L$-loop mixture beats the plain $(L+1)$-loop model in 5 of 6 ID and all 6 OOD comparisons (\cref{tab:main}), though the smallest OOD win, 0.10\% at 150M from two to three loops, is a near-tie.
Averaged over the two loop counts, its ID lead grows with depth from $-0.15\%$ at 150M to 0.56\% and 0.91\%, and its OOD lead from 1.60\% to 2.49\% and 2.61\%.

From two to three loops, the ID margin grows with depth.
The 2-loop mixture trails the 3-loop model by 0.73\% at 150M, its one ID loss, but leads it by 0.46\% at 250M and by 1.48\% at 500M.
The change comes mostly from the plain side. A third loop lowers the plain model's ID perplexity by 4.89\% at 150M, 3.06\% at 250M and only 1.05\% at 500M, while the 2-loop mixture's own gain falls more slowly, from 4.20\% to 2.52\%.
Out of distribution, a third loop barely changes the two larger plain models ($-0.18\%$ and $+0.37\%$), so most of the OOD margin there is the mixture's own gain.
From three to four loops, the 3-loop mixture beats the plain 4-loop model in both ID and OOD perplexity at every size.

\paragraph{A grown reference.}
The plain $(L+1)$-loop model also differs from the mixture in its training history, since it trains from scratch while the mixture continues the plain $L$-loop model from 2B tokens, and in its loss weights, since its final prediction gets weight $2/(L+2)$ instead of the mixture's $2/(L+1)$.
To rule both out, at 150M and 250M we grow the plain $L$-loop model to $L+1$ loops at the mixture's 2B-token starting point, weight its final prediction by $2/(L+1)$, and train it on the same tokens.
The mixture beats this grown model in all eight comparisons, by 0.16\% to 0.96\% in ID and 1.21\% to 2.71\% in OOD perplexity (\cref{tab:grown} in \cref{app:grown}).
Growing costs the plain model 0.06\% to 0.89\% in ID perplexity, so we keep the from-scratch model as our main reference.

{\setlength{\intextsep}{9pt}\begin{figure}[H]
\centering
\includegraphics[width=\columnwidth]{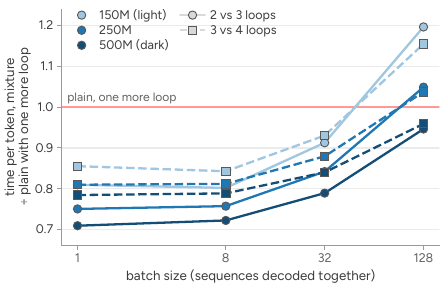}
\caption{\textbf{The final-loop mixture generates faster than a plain model with one more loop, except at large batches in small models.} Time per generated token of the $L$-loop mixture divided by that of the plain $(L{+}1)$-loop model, with key-value caching on one A100 GPU; below 1 means the mixture is faster. Solid: $L=2$; dashed: $L=3$.}
\label{fig:generation}
\end{figure}
}
\subsection{Branching also generates faster}
\label{sec:scaling-speed}

FLOPs charge the mixture for its second readout at every position (\cref{sec:method-cost}), but in generation its branches run side by side as one batch. Per token, the mixture applies the block $L$ times in sequence instead of $L+1$, and it keeps as many key-value caches as the $(L+1)$-loop model.
We measured generation speed with key-value caching and CUDA graphs, decoding 128 tokens after a 128-token prompt in bf16 on one A100 GPU (\cref{app:generation}).
At batch size one, the mixture needs 14--29\% less time per token than the plain $(L+1)$-loop model, and the saving grows with depth, from 19\% to 29\% for the 2-loop mixture and from 14\% to 22\% for the 3-loop one (\cref{fig:generation}).
The saving shrinks as larger batches make decoding compute-bound. At batch size 128 the second readout makes the mixture 15--20\% slower at 150M and 4--5\% slower at 250M, while it stays 4--5\% faster at 500M, where the readout is small next to the block.
A long prompt costs about the same for both models, because only its last position needs both readouts.

\subsection{Same-token gains at every size}
\label{sec:scaling-tokens}

Against the plain model with the same loops and the same 10B tokens, the mixture improves ID and OOD perplexity in every cell (\cref{tab:main}).
The gain shrinks as the plain model gets stronger but does not vanish - the 4-loop, 500M model still gains 1.23\% ID and 1.96\% OOD.
This comparison measures what the mixture adds for a fixed amount of training data, which matters when unique data is scarce \citep{muennighoff2023scaling}.

\subsection{Equal training FLOPs}
\label{sec:scaling-compute}

Against the plain model continued on more tokens (\cref{sec:setup}), the mixture still wins out of distribution in all nine cells, by 3.14\%, 2.53\% and 0.60\% on average at the three sizes.
In distribution, its gain shrinks from 1.29\% at 150M to 0.80\% at 250M and reaches parity at 500M. Depth is the likely reason. The mixture only changes what the last loop computes, and in deeper models the last loop does little.
Within a plain 3-loop model, the readout after the last loop is 1.97\% better in ID perplexity than the one before it at 150M, but only 0.28\% better at 500M (\cref{fig:loop_readouts}).
This effect makes an extra loop worth less in a deeper model, which is why the mixture's lead over adding a loop grows with size (\cref{sec:scaling-loop}).

\section{Analysis}
\label{sec:analysis}

\subsection{Where the gains come from}
\label{sec:analysis-tokens}

\begin{figure*}[t]
  \centering
  \includegraphics[width=\textwidth]{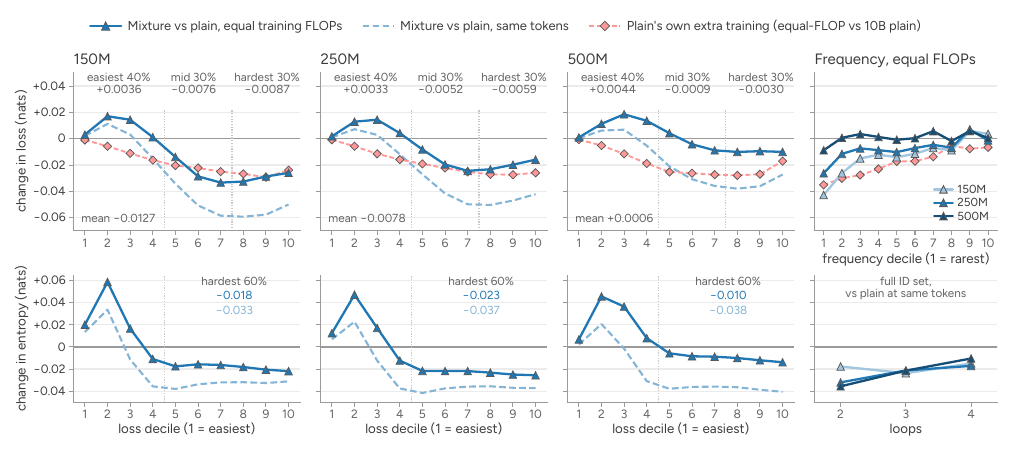}
  \caption{\textbf{The mixture gains on hard and rare tokens, and is more confident where it gains.}
  Per-token change in loss (top) and predictive entropy (bottom), mixture minus plain, by loss decile ($K{=}2$); negative = lower.
  Light red: the plain model's own extra training.
  Right column: loss change by target-token frequency, and entropy change over the full ID set by loop count.}
  \label{fig:tokens}
\end{figure*}

We split 2.1M held-out ID tokens into ten deciles by the average loss of the two models being compared (\cref{fig:tokens}), and at every size the gains sit on the hard tokens.
At equal training FLOPs, the hardest 60\% of tokens lower the mixture's mean loss by 0.0163, 0.0111 and 0.0038 nats per token at the three sizes, while the easiest 40\% raise it by 0.0036, 0.0033 and 0.0044.
The gain on hard tokens shrinks with scale but the cost on easy tokens does not, which is why the two models tie in ID perplexity at 500M (\cref{sec:scaling-compute}).
Rare target tokens show the same pattern. At every size, the mixture's largest advantage is on the rarest tenth of targets.
Extra training behaves differently and improves every decile at every size, the easiest included.

\subsection{What the branches learn}
\label{sec:analysis-branches}

With $K = 2$, the mixture has a plain branch and one offset branch, and at three and four loops they split the work into a generalist and a specialist (\cref{fig:branches} in \cref{app:analysis}).
There, the plain branch alone is within 2--6\% of the plain model and gets most of the gate's weight.
The offset branch alone is 93--125\% worse, yet it is the better branch on about 36\% of tokens - it only needs to be right where the plain branch is wrong.
To measure how differently the two branches predict, we score each token with whichever branch gave the true token the higher probability.
Averaged over two to four loops, this oracle has 22.2\%, 21.6\% and 21.0\% lower perplexity than the mixture at the three sizes.
The gap would be zero if the branches made the same predictions, and it barely shrinks with scale, indicating the branches do not collapse into one as the model grows.

\subsection{Is the gain just hedging?}
\label{sec:analysis-hedging}

A mixture is usually broader than its components, so it could lower its loss by hedging (spreading probability over more candidates).
Three results argue against this.
First, the mixture is sharper exactly where it gains. On the hardest 60\% of tokens its predictive entropy is 0.033 to 0.038 nats below the same-token plain model's and 0.010 to 0.023 nats below the equal-FLOP model's (\cref{fig:tokens}, bottom row).
Only on the easiest 30\% of tokens which both models already predict well, is the mixture less sure than the plain model (entropy 0.006 to 0.032 nats higher).
Second, a temperature cannot reproduce the gain. The best temperature on ID text is 1.00 for every model, and even an oracle that fits a separate temperature to each OOD corpus changes the mixture's equal-FLOP OOD advantage by at most 0.05 points (\cref{tab:temperature} in \cref{app:ood}).
Third, LAMBADA accuracy, which depends only on the greedy prediction and so cannot change with temperature, improves in every setting (\cref{sec:analysis-accuracy}).
The mixture gains mainly by putting more probability on the right token where the plain model is unsure.

\subsection{Downstream accuracy}
\label{sec:analysis-accuracy}

\begin{table*}[t]
\centering
\caption{\textbf{Downstream accuracy: the gains concentrate on language modelling and cloze.} Mixture minus plain in accuracy points ($K{=}2$, mean over 2--4 loops). \emph{Avg}: group mean. Blue: mixture better, darker for a larger gain; red: plain better; white: within 0.05 points.}
\label{tab:accuracy}
\small
\setlength{\tabcolsep}{4pt}
\begin{tabular}{@{}lrrrrrrrrrrrr@{}}
\toprule
 & \multicolumn{6}{c}{Language modelling \& cloze} & \multicolumn{6}{c}{Knowledge \& reasoning QA} \\
\cmidrule(lr){2-7} \cmidrule(l){8-13}
 & LAMBADA & CBT & HellaSwag & BLiMP & SWAG & \textbf{Avg} & ARC-E & PIQA & SIQA & RACE & OBQA$^{\dagger}$ & \textbf{Avg} \\
\midrule
\multicolumn{13}{@{}l}{\emph{Equal training FLOPs}} \\
\quad 150M & \cellcolor{mixblue!50!white}$+$3.21 & \cellcolor{mixblue!21!white}$+$0.93 & \cellcolor{mixblue!12!white}$+$0.26 & \cellcolor{mixblue!14!white}$+$0.40 & \cellcolor{mixblue!12!white}$+$0.30 & \cellcolor{mixblue!22!white}\textbf{\boldmath$+$1.02} & $-$0.03 & \cellcolor{mixblue!13!white}$+$0.33 & \cellcolor{mixblue!12!white}$+$0.29 & \cellcolor{mixblue!10!white}$+$0.16 & \cellcolor{loopred!18!white}$-$1.00 & \cellcolor{loopred!18!white}\textbf{\boldmath$-$0.05} \\
\quad 250M & \cellcolor{mixblue!35!white}$+$1.92 & \cellcolor{mixblue!18!white}$+$0.71 & \cellcolor{mixblue!10!white}$+$0.11 & \cellcolor{mixblue!11!white}$+$0.20 & \cellcolor{mixblue!11!white}$+$0.18 & \cellcolor{mixblue!17!white}\textbf{\boldmath$+$0.62} & \cellcolor{loopred!18!white}$-$0.41 & \cellcolor{mixblue!10!white}$+$0.15 & \cellcolor{mixblue!9!white}$+$0.09 & \cellcolor{mixblue!11!white}$+$0.22 & \cellcolor{loopred!18!white}$-$0.07 & \textbf{\boldmath0.00} \\
\quad 500M & \cellcolor{mixblue!36!white}$+$2.00 & \cellcolor{loopred!18!white}$-$0.08 & \cellcolor{mixblue!12!white}$+$0.26 & $+$0.03 & \cellcolor{mixblue!11!white}$+$0.18 & \cellcolor{mixblue!15!white}\textbf{\boldmath$+$0.48} & \cellcolor{loopred!18!white}$-$0.53 & \cellcolor{loopred!18!white}$-$0.47 & \cellcolor{loopred!18!white}$-$0.17 & \cellcolor{loopred!18!white}$-$0.51 & \cellcolor{mixblue!16!white}$+$0.60 & \cellcolor{loopred!18!white}\textbf{\boldmath$-$0.22} \\
\midrule
\multicolumn{13}{@{}l}{\emph{Same tokens (10B)}} \\
\quad 150M & \cellcolor{mixblue!50!white}$+$3.05 & \cellcolor{mixblue!25!white}$+$1.19 & \cellcolor{mixblue!14!white}$+$0.41 & \cellcolor{mixblue!15!white}$+$0.48 & \cellcolor{mixblue!17!white}$+$0.68 & \cellcolor{mixblue!24!white}\textbf{\boldmath$+$1.16} & \cellcolor{mixblue!12!white}$+$0.27 & \cellcolor{mixblue!16!white}$+$0.56 & \cellcolor{mixblue!9!white}$+$0.09 & \cellcolor{mixblue!11!white}$+$0.22 & \cellcolor{loopred!18!white}$-$0.20 & \cellcolor{mixblue!11!white}\textbf{\boldmath$+$0.19} \\
\quad 250M & \cellcolor{mixblue!36!white}$+$2.02 & \cellcolor{mixblue!18!white}$+$0.75 & \cellcolor{mixblue!14!white}$+$0.42 & \cellcolor{mixblue!14!white}$+$0.45 & \cellcolor{mixblue!15!white}$+$0.53 & \cellcolor{mixblue!20!white}\textbf{\boldmath$+$0.84} & \cellcolor{loopred!18!white}$-$0.07 & \cellcolor{mixblue!14!white}$+$0.42 & \cellcolor{mixblue!11!white}$+$0.22 & \cellcolor{loopred!18!white}$-$0.22 & \cellcolor{loopred!18!white}$-$0.33 & \textbf{\boldmath0.00} \\
\quad 500M & \cellcolor{mixblue!37!white}$+$2.07 & \cellcolor{mixblue!12!white}$+$0.28 & \cellcolor{mixblue!18!white}$+$0.73 & \cellcolor{mixblue!11!white}$+$0.22 & \cellcolor{mixblue!15!white}$+$0.53 & \cellcolor{mixblue!19!white}\textbf{\boldmath$+$0.77} & \cellcolor{loopred!18!white}$-$0.27 & \cellcolor{loopred!18!white}$-$0.18 & \cellcolor{loopred!18!white}$-$0.10 & \cellcolor{loopred!18!white}$-$0.16 & \cellcolor{mixblue!14!white}$+$0.40 & \cellcolor{loopred!18!white}\textbf{\boldmath$-$0.06} \\
\bottomrule
\end{tabular}
\par\smallskip
{\footnotesize $^{\dagger}$OBQA has only 500 questions (one question is 0.2 points) and is scored 5-shot; all other benchmarks are zero-shot. Metrics: \cref{app:accuracy}.}
\end{table*}

The mixture's lower perplexity carries over to language-modeling and cloze tasks, but not to knowledge and reasoning QA (\cref{tab:accuracy}).
The language-modeling and cloze average rises at every size - 0.48 to 1.02 points at equal FLOPs.
The knowledge and reasoning average barely moves at equal FLOPs: $-0.05$ and $0.00$ points at the two smaller sizes and $-0.22$ at 500M.

This split follows the per-token results of \cref{sec:analysis-tokens}.
LAMBADA and CBT score the probability of one specific word in its context - the last word of a passage, chosen so that it can be guessed only from the wider context \citep{paperno2016lambada}, or a missing noun after 20 sentences of a story \citep{hill2016goldilocks}.
Such words are often rare and hard to predict, which is where the mixture gains most.
On the LAMBADA target words, the mixture at equal FLOPs lowers perplexity by 42.4\%, 30.2\% and 25.1\% at the three sizes, while the plain model's extra training to the same budget lowers it by at most 4.4\% (\cref{fig:accuracy}a in \cref{app:accuracy}).
\looseness=-1

The mixture also gets more accuracy out of each unit of perplexity than extra training does.
Relative to the plain model trained on 10B tokens, the mixture trained on the same tokens lowers ID perplexity by 3.3\% on average, and training the plain model for longer lowers it by a similar 3.0\% (averaged over all 27 settings of size, loop count and $K$).
Yet the mixture raises the language-modeling and cloze average by 1.11 points, and extra training by only 0.43.
Per 1\% of perplexity, that is 0.31 points against 0.14 (\cref{fig:accuracy}b).
\looseness=-1

\section{Related Work}
\label{sec:related}

\paragraph{Looped models.}
Looped models descend from Universal Transformers \citep{dehghani2019universal}, can emulate programs and learn iterative algorithms \citep{giannou2023looped,yang2024looped,fan2025looped}, rival much deeper unshared models on reasoning \citep{saunshi2025reasoning}, and now train at scale by repeating the whole block \citep{geiping2025scaling,zhu2025scaling} or a middle block between unshared input and output layers \citep{fishman2026dory,tml2026inkling}. Loopie instead repeats each layer before moving to the next \citep{gao2026loop}.
Related designs relax the weight sharing \citep{bae2025relaxed}, add experts \citep{csordas2024moeut}, or learn how many steps each input gets \citep{graves2016adaptive,banino2021pondernet,bae2025mixture}.
All of them spend extra compute in series, and \citet{schwethelm2026much} find that a shared recurrence is worth less than a unique layer at equal training compute, in line with the falling returns from depth \citep{levine2020limits,petty2024impact}.

\paragraph{Multiple hypotheses and mixtures.}
Multiple-choice learning and its variants train several hypotheses on a best-of-$K$ (oracle) loss \citep{guzmanrivera2012multiple,lee2016stochastic,rupprecht2017learning}, and IMLE pulls the nearest of several samples toward each datapoint \citep{li2018implicit}.
These methods train only the winning hypothesis, chosen with the target. We instead train the mixture that makes the prediction at test time, as mixture density networks and mixtures of experts do \citep{bishop1994mixture,jacobs1991adaptive}.
In the translation mixtures of \citet{shen2019mixture}, components likewise share one decoder and differ only by a learned embedding.
GTS also learns to perturb a latent state, but it samples perturbations of a frozen model at inference and selects among them \citep{wang2026gts}.
Closest to our work, Energy-Based Reasoners \citep{chen2026energy} also keep several latent candidates in recurrent models. Each loop is a gradient step on a learned energy over latent states, and exploration-based training helps the model find several solution modes.
They evaluate on algorithmic reasoning tasks such as Sudoku-Extreme, while we study language modelling and train the mixture of branches directly.

\paragraph{Output mixtures, parallel and test-time computation.}
A single softmax over one hidden state limits which next-token distributions a language model can express \citep{yang2018breaking,chang2022softmax,godey2024small}.
Mixtures of softmaxes lift this limit with several projections of one state \citep{yang2018breaking}, and ParScale runs $P$ copies of a whole network with learned input prefixes and aggregates their outputs \citep{chen2025parallel}.
Our branches sit in between. Each reruns only the shared last loop from its own offset state, and our readout-mixture control, the mixture-of-softmaxes analogue, recovers less of the gain (\cref{sec:design-components}).
Pause tokens \citep{goyal2024think} and continuous thoughts \citep{hao2025training} instead add test-time compute as extra positions, which can be worth more than extra parameters \citep{snell2025scaling}. Our branches run in parallel at each position, with no extra tokens, sampling or verifier.

\section{Conclusion}
\label{sec:conclusion}

Should a looped language model spend its extra compute looping deeper or branching wider?
In our experiments, branching is the better choice.
Our final-loop mixture runs the last loop twice, once from the plain state and once from a learned offset of it, and a learned gate mixes the two predictions. This costs as much to train as one more loop. Yet, when trained on the same tokens, the mixture beats the plain extra loop model in 5 of 6 in-distribution and 6 of 6 out-of-distribution settings, and the mixture's lead grows as the looped block gets deeper. Moreover, because the mixture's two branches run side by side rather than one after the other, it generates tokens 14--29\% faster at batch size one.

The mixture's gains come from hard and rare tokens, on which it becomes more confident rather than hedging, and they carry over to language-modeling and cloze accuracy.
Against a plain model with the same number of loops and trained on more tokens until its training compute matches the mixture's, the mixture still leads out of distribution at every size, while in distribution the two tie at 500M.
Taken together, a looped model with the budget for one more loop is better off branching, especially when the block is deep.

\paragraph{Limitations and future work.}
Our results come from a single seed (42) and one training recipe whose learning rate we did not tune (\cref{app:details}), and we built the equal-FLOP plain models by continuing plain runs at their final learning rate. Our scale is also limited - the largest plain model has 511M parameters, every model is trained on 10B tokens, and the component controls and the grown model were run only at 150M and 250M.
Within this range, two trends point in opposite directions.
The mixture's gain over the plain model with the same number of loops shrinks with size, while its lead over a plain model with one more loop grows. We cannot say which trend continues at larger scale. The mixture's speed advantage also shrinks as the batch size grows. Large batches make decoding limited by compute rather than by sequential depth, and the mixture's second readout then costs extra time. Finally, our speed measurements were done on one GPU type, and we leave layer-loop models (\cref{sec:background}) to future work.

\raggedbottom

\bibliography{refs}
\bibliographystyle{icml2027}

\flushbottom
\newpage
\appendix
\onecolumn

\section{Model, Training and Evaluation Details}
\label{app:details}

Throughout the appendix, a percentage is a perplexity change relative to the stated reference, $100\,(e^{\ell - \ell_{\mathrm{ref}}} - 1)$ for mean losses $\ell$ in nats, and a negative value means the mixture or variant is better.
We use $K = 2$ branches unless stated otherwise.
\Cref{tab:hparams} collects the settings.

\paragraph{Backbone.}
Each preset's block is a stack of $n$ pre-norm transformer layers \citep{vaswani2017attention}.
A layer computes $\bm{x} \leftarrow \bm{x} + \mathrm{Attn}(\RMSNorm(\bm{x}))$ and then $\bm{x} \leftarrow \bm{x} + \mathrm{MLP}(\RMSNorm(\bm{x}))$, with RMSNorm \citep{zhang2019root}.
Attention is causal multi-head attention with head dimension 128.
The MLP is a SwiGLU network \citep{shazeer2020glu} with hidden width $2.75d$, which is 4224 at $d = 1536$.
There are no biases and no dropout.
Tokens come from the GPT-2 tokenizer with a vocabulary of 50,257 \citep{radford2019language}.
Positions use a learned absolute embedding over the 1,024-token context, and the input and output embeddings are tied.
\Cref{tab:setup} lists the main presets; its parameter counts exclude the 1.6M position embedding.
\begin{table}[h]
\centering
\caption{\textbf{Model presets.} Training FLOPs include a readout after every loop; the last row is the $K{=}2$ mixture's parameter overhead.}
\label{tab:setup}
\small
\setlength{\tabcolsep}{4pt}
\begin{tabular}{@{}lrrr@{}}
\toprule
 & 150M & 250M & 500M \\
\midrule
Layers $\times$ width & 3 $\times$ 1536 & 6 $\times$ 1536 & 15 $\times$ 1536 \\
Parameters (M) & 163.9 & 250.6 & 510.8 \\
\quad shared block (M) & 86.7 & 173.4 & 433.6 \\
\midrule
\multicolumn{4}{@{}l}{\emph{Training GFLOPs per token}} \\
\quad $L = 2$ loops & 2.02 & 3.12 & 6.41 \\
\quad $L = 3$ loops & 3.04 & 4.68 & 9.62 \\
\quad $L = 4$ loops & 4.05 & 6.24 & 12.82 \\
\midrule
$K{=}2$ mixture (M) & $+$4.7 (2.9\%) & $+$4.7 (1.9\%) & $+$4.7 (0.9\%) \\
\bottomrule
\end{tabular}
\end{table}

The wide presets of \cref{app:widedeep} use 3 layers of width 2048 or 3072, with 16 or 24 heads.

\paragraph{Loops and readouts.}
The loops follow \cref{eq:loop}: the input embedding, token plus position, is added back with scale 1 before every loop after the first.
One readout, a final RMSNorm followed by the tied embedding, is applied after every loop, and the next loop receives the state before this norm.
The progressive weights of \cref{eq:progressive} are $(1/3, 2/3)$ for two loops, $(1/6, 1/3, 1/2)$ for three and $(0.1, 0.2, 0.3, 0.4)$ for four.
We chose these progressive weights over uniform weights ($w_l = 1/L$) in preliminary plain runs at 150M and at 250M (3 layers of width 2048), with two to five loops, all compared at the 6B-token checkpoint (\cref{tab:weighting}).
Progressive weights gave the lower final-loop perplexity in all eight settings, both in distribution and out of distribution, for example 28.41 against 29.40 in distribution at 150M with three loops.
The price is a weaker first readout (35.32 against 32.53 in the same model), which no model uses at test time.
\begin{table}[t]
\caption{\textbf{Progressive loss weights give a better final loop than uniform weights.} Plain looped models at 6B tokens, perplexity of the final readout (ID and OOD) and of the first readout (ID); progressive $w_l = 2l/(L(L+1))$, uniform $w_l = 1/L$.}
\label{tab:weighting}
\centering
\small
\begin{tabular}{llrrrrrr}
\toprule
 & & \multicolumn{2}{c}{final loop, ID} & \multicolumn{2}{c}{final loop, OOD} & \multicolumn{2}{c}{loop 1, ID} \\
\cmidrule(lr){3-4}\cmidrule(lr){5-6}\cmidrule(lr){7-8}
model & $L$ & progressive & uniform & progressive & uniform & progressive & uniform \\
\midrule
150M & 2 & \textbf{29.95} & 30.72 & \textbf{30.93} & 31.93 & 32.64 & 31.67 \\
 & 3 & \textbf{28.41} & 29.40 & \textbf{29.18} & 30.43 & 35.32 & 32.53 \\
 & 4 & \textbf{27.75} & 28.65 & \textbf{28.87} & 29.66 & 38.50 & 33.75 \\
 & 5 & \textbf{27.41} & 28.07 & \textbf{28.43} & 29.07 & 42.12 & 34.86 \\
\midrule
250M (3$\times$2048) & 2 & \textbf{26.95} & 27.74 & \textbf{28.78} & 30.02 & 29.98 & 29.16 \\
 & 3 & \textbf{25.35} & 26.10 & \textbf{26.38} & 27.19 & 31.97 & 29.32 \\
 & 4 & \textbf{24.85} & 25.39 & \textbf{26.09} & 26.99 & 35.34 & 30.31 \\
 & 5 & \textbf{24.52} & 25.00 & \textbf{25.91} & 26.23 & 38.89 & 31.47 \\
\bottomrule
\end{tabular}
\end{table}

The plain baselines are trained from scratch with every weight drawn from $\mathcal{N}(0, 0.02^2)$, except the residual output projections, which use standard deviation $0.02/\sqrt{2nL}$.

\paragraph{Offsets and gate.}
The offset network and the gate both read $\bm{u} = \RMSNorm_g(\h)$, a norm with its own learned gain.
$W_{\mathrm{in}} \in \mathbb{R}^{d \times d}$ is shared by all offsets, each $W_{\mathrm{out},k}$ is a $d \times d$ matrix, and the offset network has no biases.
The gate is a linear map from $d$ inputs to $K$ logits, with a bias.
The offset is added before the input injection, so branch $k$ computes $f_\theta(\h + \bm{\delta}_k + \bm{e})$, as in \cref{eq:mix}.
The $K$ branches run as one batch with $K$ times as many sequences, and each branch attends only to its own earlier states.
Under bf16 autocast, the branch log-softmaxes, the gate's log-softmax and the log-sum-exp of \cref{eq:mix} are computed in fp32.
The model returns $\log \pmix$ as its output, so every loss and evaluator treats it like ordinary logits.

\paragraph{Generation.}
At each step, the gate-weighted branch distributions are combined into $\pmix$, and the next token is chosen from $\pmix$, as in any language model.
Our speed benchmark decodes greedily, taking the most likely token under $\pmix$.

\paragraph{Initialization of the new parameters.}
The entries of $W_{\mathrm{in}}$ are drawn from $\mathcal{N}(0, 1/d)$, which gives its pre-activations unit variance.
The entries of $W_{\mathrm{out},k}$ have standard deviation $\rho / \sqrt{d\, \mathbb{E}[\SiLU(z)^2]}$, where $z \sim \mathcal{N}(0,1)$ and $\mathbb{E}[\SiLU(z)^2] \approx 0.356$, so every offset coordinate starts with RMS $\rho = 0.1$.
At the 2B-token branch point, the states before the last loop of the plain 150M models have RMS 0.74, 1.02 and 1.30 at two, three and four loops, so the initial offsets are 8--13\% of the state.
The gate starts at zero, so every branch starts with weight $1/K$.
The offsets start nonzero because, with $K \ge 3$, offsets that all started at zero would receive identical gradients and stay identical.

\paragraph{Optimization of the new parameters.}
The offset network and the gate get their own AdamW parameter groups, with weight decay 0.2 on their matrices and none on the norm gain and the gate bias.
At iteration $t$, their learning rate is the shared schedule times $\min\big(1, (t - t_b + 1)/100\big)$, where $t_b$ is the branch iteration.
Without this warmup, freshly initialized Adam moments would move every new weight by a full learning-rate step at once.
Gradients are clipped jointly with the rest of the model.
All other settings are those of the plain run.

\paragraph{Branching and data order.}
Branching restores the plain model's weights, AdamW moments, iteration count and token count at 2B tokens.
The language model's optimizer state and learning-rate schedule therefore continue unchanged.
We branch at 2B tokens because by then gradient clipping has stopped triggering and the last loop already helps.
The training data are the first 25B tokens of FineWeb-Edu \citep{penedo2024fineweb}, with an end-of-text token after every document, concatenated into one stream.
The stream is cut into non-overlapping windows of 1,025 tokens, 1,024 inputs plus the shifted targets, which are shuffled once.
Windows can cross document boundaries, and attention is not masked there.
The order of the windows depends only on the iteration index.
A mixture and its plain baseline thus see the same tokens in the same order, and a plain run continued past 10B tokens sees the next windows of that order.
The longest run, 22.22B tokens, stays below 25B, so no window is seen twice.

\paragraph{Evaluation.}
Every reported number uses the final prediction: the last readout of a plain model, and $\pmix$ for a mixture.
Evaluation runs under bf16 autocast, with the cross-entropy in fp32.
The in-distribution set has 249,999,360 tokens from FineWeb-Edu documents that do not occur in the training data, scored in 244,140 independent 1,024-token windows.
\Cref{app:ood} describes the out-of-distribution protocol.

\begin{table*}[!htbp]
\centering
\caption{\textbf{Training and evaluation settings.} Optimization settings are identical across all plain and mixture runs; every mixture continues its plain model from the branch point.}
\label{tab:hparams}
\small
\begin{tabular}{@{}p{0.25\textwidth}p{0.71\textwidth}@{}}
\toprule
Setting & Value \tabularnewline
\midrule
\multicolumn{2}{@{}l}{\textit{Data and model}} \tabularnewline
\raggedright Training data & \raggedright FineWeb-Edu (\texttt{sample-100BT}): first 25B tokens, documents joined with an end-of-text token; at most one epoch, so no window is repeated \tabularnewline
\raggedright Tokenizer & \raggedright GPT-2 BPE, vocabulary 50,257 \tabularnewline
\raggedright Context length & \raggedright 1,024 tokens (non-overlapping windows, stride 1,024) \tabularnewline
\raggedright Block & \raggedright pre-norm transformer layers with RMSNorm, SwiGLU MLP (width 2.75$d$), no biases, no dropout; learned absolute position embedding; tied input/output embedding \tabularnewline
\raggedright Looping & \raggedright $L \in \{2, 3, 4\}$ loops of one shared block; the input embedding is re-added before every loop after the first (scale 1.0) \tabularnewline
\raggedright Loss & \raggedright progressive loop weights $w_\ell = 2\ell/(L(L{+}1))$ on the readouts after every loop; for a mixture the last term is the mixture's negative log-likelihood \tabularnewline
\midrule
\multicolumn{2}{@{}l}{\textit{Optimization (identical for all plain and mixture runs)}} \tabularnewline
\raggedright Optimizer & \raggedright AdamW, $\beta_1 = 0.9$, $\beta_2 = 0.95$, $\epsilon =$ $10^{-8}$ (PyTorch default) \tabularnewline
\raggedright Weight decay & \raggedright 0.2 on matrices and embeddings; none on norm gains and biases \tabularnewline
\raggedright Learning rate & \raggedright peak $2\times10^{-4}$, minimum $2\times10^{-5}$ \tabularnewline
\raggedright Warmup & \raggedright linear, 1,000 iterations (1.05B tokens) \tabularnewline
\raggedright Decay & \raggedright cosine to the minimum at iteration 10,000 (10.49B tokens), constant afterwards \tabularnewline
\raggedright Batch & \raggedright 1,048,576 tokens per iteration (2 sequences $\times$ 1,024 tokens $\times$ 128 accumulation steps $\times$ 4 GPUs) \tabularnewline
\raggedright Gradient clipping & \raggedright global norm 1.0 (language model and mixture jointly) \tabularnewline
\raggedright Precision & \raggedright bf16 autocast; fp32 master weights and optimizer states; mixture log-sum-exp in fp32 \tabularnewline
\raggedright Hardware & \raggedright 4 GPUs per run, data parallel (NVIDIA H100 for almost all runs) \tabularnewline
\raggedright Seed & \raggedright 42 (model and data order) \tabularnewline
\midrule
\multicolumn{2}{@{}l}{\textit{Final-loop mixture}} \tabularnewline
\raggedright Branch point & \raggedright plain $L$-loop checkpoint at 2.00B tokens (iteration 1,908; learning rate $1.96\times10^{-4}$); language-model weights, optimizer moments and schedule continue unchanged \tabularnewline
\raggedright Training length & \raggedright 10.00B tokens in total: 8.00B tokens (7,629 iterations) after the branch \tabularnewline
\raggedright Branches & \raggedright $K \in \{2, 3, 4\}$; branch 0 is the plain last loop ($\delta_0 = 0$); offsets $\delta_k = W_{\mathrm{out},k}\,\mathrm{SiLU}(W_{\mathrm{in}}\,\mathrm{RMSNorm}(h))$ with hidden width $d$ and $W_{\mathrm{in}}$ shared by all offsets \tabularnewline
\raggedright Offset initialization & \raggedright $W_{\mathrm{out},k}$ scaled so every offset coordinate starts with RMS 0.1; $W_{\mathrm{in}} \sim \mathcal{N}(0, 1/d)$ \tabularnewline
\raggedright Gate initialization & \raggedright zero weight and bias, so $\pi_k = 1/K$ at the branch \tabularnewline
\raggedright Mixture learning rate & \raggedright linear warmup over the first 100 iterations after the branch, then the shared schedule; weight decay 0.2 on its matrices, none on its RMSNorm gain and gate bias \tabularnewline
\raggedright Added parameters & \raggedright 4.72M / 7.08M / 9.44M at $K = 2/3/4$ ($d = 1536$); all weights are trained \tabularnewline
\midrule
\multicolumn{2}{@{}l}{\textit{Evaluation}} \tabularnewline
\raggedright In-distribution (ID) & \raggedright 249,999,360 held-out FineWeb-Edu tokens (no document overlap with training), independent 1,024-token windows \tabularnewline
\raggedright Out-of-distribution (OOD) & \raggedright 11 corpora, 307,907,135 tokens; OOD loss = unweighted mean of the per-corpus mean losses (Table~\ref{tab:ood_domains}) \tabularnewline
\bottomrule
\end{tabular}
\end{table*}

\newpage

\section{FLOP Accounting and Matched Checkpoints}
\label{app:flops}

\paragraph{What we count.}
We count the FLOPs of matrix multiplications, two per multiply-add, and charge training three times the forward pass.
Per token, a transformer layer costs $2(4d^2 + 3 d\, d_{\mathrm{ff}})$ for the attention projections and the SwiGLU MLP, plus $4 d\, n_{\mathrm{keys}}$ for attention scores and values.
Under causal masking, a query sees $(T+1)/2 = 512.5$ keys on average at $T = 1024$; we use this average for training and for inference.
A readout costs $2dV$.
Embedding lookups, norms and softmaxes are ignored.

At 150M, one loop costs 173.4M FLOPs per token in matrix multiplications and 9.4M in attention, and one readout costs 154.4M.
At width 1536 a readout thus costs almost as much as a loop.
Because training reads out after every loop, readouts take 46\% of the training FLOPs at 150M, 30\% at 250M and 14\% at 500M.
Attention takes 2.8\%, 3.6\% and 4.4\%.

\paragraph{Training cost.}
Write $C_{\mathrm{loop}}$ and $C_{\mathrm{read}}$ for the forward cost per token of one loop and one readout.
A plain $L$-loop model costs $3L(C_{\mathrm{loop}} + C_{\mathrm{read}})$ per token to train.
A mixture runs loops $1, \dots, L-1$ once and the last loop $K$ times, each followed by a readout.
It costs $3\big[(L-1+K)(C_{\mathrm{loop}} + C_{\mathrm{read}}) + C_{\mathrm{off}} + C_{\mathrm{gate}}\big]$, with $C_{\mathrm{off}} = 2Kd^2$ for the offset network and $C_{\mathrm{gate}} = 2dK$ for the gate.
With $K = 2$, this is the cost of a plain $(L+1)$-loop model plus the offset network and gate: 1.002 to 1.009 times its training FLOPs per token in the main series.
The readout mixture of \cref{app:controls} runs $L$ loops and $L-1+K$ readouts.
Branching after loop $a$ runs $a + (L-a)K$ loop passes and $L-1+K$ readouts.

\paragraph{Inference cost.}
At inference only the final prediction is read out.
A plain model costs $L C_{\mathrm{loop}} + C_{\mathrm{read}}$ per token, and a mixture $(L-1+K) C_{\mathrm{loop}} + K C_{\mathrm{read}} + C_{\mathrm{off}} + C_{\mathrm{gate}}$.
With $K = 2$, this is 1.67, 1.49 and 1.39 times the plain model with the same number of loops at 150M, and 1.54, 1.37 and 1.28 times at 500M, for two, three and four loops.
Against the plain model with one more loop, the overhead is 4.3\% to 23.3\%.
The branches run as one batch, so a mixture applies the block $L$ times in sequence, one loop fewer than the plain $(L+1)$-loop model.
In cached generation, every branch keeps its own key-value cache for the last loop, so a mixture stores $(L-1+K)/L$ times the plain model's cache, as much as a plain $(L+1)$-loop model when $K = 2$; \cref{app:generation} measures generation speed.
Cross-loop parallelism, which computes different loops for different tokens in one pass \citep{wu2025parallel}, could also hide part of the latency of extra loops; we did not test it with either model.
Counting attention over all $T$ keys instead of the causal average changes the training cost ratios by less than 0.001 and the inference ratios by at most 0.02.

\paragraph{Matching training compute.}
A mixture trains as the plain $L$-loop model for its first 2,000,683,008 tokens and as a mixture for the remaining 7,999,586,304 tokens.
If $c$ is its training cost per token relative to the plain $L$-loop model, the plain model matches its total training FLOPs after $2{,}000{,}683{,}008 + 7{,}999{,}586{,}304\, c$ tokens.
The equal-FLOP plain model is the same plain run, continued past 10B tokens with the same optimizer state and schedule.
We use its saved checkpoint nearest the target (\cref{tab:matched}).
The resulting mismatch in training compute lies between $-0.76\%$ and $+0.60\%$.
At $K = 4$ the plain runs were stopped at the target, so the mismatch is within 0.01\%.
The same-token plain checkpoints are three iterations, 0.03\% of the tokens, past the mixture's 10B checkpoint at 150M and 500M, and at the same point at 250M.

\paragraph{Whole runs.}
The add-a-loop reference is a plain $(L+1)$-loop model trained from scratch for 10B tokens.
A mixture spends its first 2B tokens as the cheaper $L$-loop model, so with $K = 2$ its whole run costs 0.935 to 0.955 times the training FLOPs of that reference.

\paragraph{Wall-clock time and memory.}
FLOPs are our cost measure, because measured times depend on the node and the job, which we did not control.
With three loops, the median time per training iteration rose from 7.09 to 10.61\,s at 150M, from 8.06 to 13.40\,s at 250M and from 15.75 to 20.26\,s at 500M.
These ratios, 1.50, 1.66 and 1.29, scatter around the FLOP ratio of about 1.34.
Peak memory per GPU rose from 9.7 to 12.4\,GB, from 12.4 to 16.6\,GB and from 26.7 to 29.4\,GB, because the last loop's activations and the branch log-probabilities are stored $K$ times.

\begin{table*}[!htbp]
\centering
\caption{\textbf{Matching training compute.} \emph{Cost}: mixture training FLOPs per token relative to the plain $L$-loop model. \emph{Target}, \emph{Used}: plain-model tokens (B) at equal FLOPs and of the checkpoint used. $\Delta$: compute mismatch, positive when the plain model received more.}
\label{tab:matched}
\footnotesize
\setlength{\tabcolsep}{4.5pt}
\begin{tabular}{@{}lcrrrrrrrrrrrr@{}}
\toprule
 & & \multicolumn{4}{c}{$K = 2$} & \multicolumn{4}{c}{$K = 3$} & \multicolumn{4}{c}{$K = 4$} \\
\cmidrule(lr){3-6}\cmidrule(lr){7-10}\cmidrule(l){11-14}
Model & $L$ & Cost & Target & Used & $\Delta$ (\%) & Cost & Target & Used & $\Delta$ (\%) & Cost & Target & Used & $\Delta$ (\%) \\
\midrule
150M & 2 & 1.514 & 14.112 & 14.005 & $-$0.76 & 2.021 & 18.168 & 18.044 & $-$0.68 & 2.528 & 22.224 & 22.225 & 0.00 \\
 & 3 & 1.343 & 12.741 & 12.781 & $+$0.31 & 1.681 & 15.445 & 15.538 & $+$0.60 & 2.019 & 18.149 & 18.151 & $+$0.01 \\
 & 4 & 1.257 & 12.056 & 12.004 & $-$0.43 & 1.511 & 14.084 & 14.005 & $-$0.56 & 1.764 & 16.112 & 16.112 & 0.00 \\
\midrule
250M & 2 & 1.509 & 14.073 & 14.005 & $-$0.48 & 2.014 & 18.109 & 18.006 & $-$0.57 & 2.518 & 22.145 & 22.146 & 0.00 \\
 & 3 & 1.339 & 12.715 & 12.671 & $-$0.35 & 1.676 & 15.406 & 15.339 & $-$0.44 & 2.012 & 18.097 & 18.097 & 0.00 \\
 & 4 & 1.255 & 12.036 & 12.004 & $-$0.27 & 1.507 & 14.055 & 14.005 & $-$0.35 & 1.759 & 16.073 & 16.074 & $+$0.01 \\
\midrule
500M & 2 & 1.504 & 14.035 & 14.005 & $-$0.22 & 2.007 & 18.053 & 18.006 & $-$0.26 & 2.509 & 22.070 & 22.071 & $+$0.01 \\
 & 3 & 1.336 & 12.690 & 12.671 & $-$0.15 & 1.671 & 15.369 & 15.339 & $-$0.20 & 2.006 & 18.047 & 18.047 & 0.00 \\
 & 4 & 1.252 & 12.018 & 12.004 & $-$0.11 & 1.503 & 14.027 & 14.005 & $-$0.16 & 1.754 & 16.035 & 16.037 & $+$0.01 \\
\bottomrule
\end{tabular}
\end{table*}

\clearpage
\section{Generation Speed}
\label{app:generation}

\paragraph{Implementation.}
Cached generation keeps a key-value cache for every loop and layer, because the shared block sees different states at different loops.
In a mixture, the loops before the branch point run once and the $K$ branches of the last loop run as one batch of $K$ rows per sequence, each with its own cache, exactly as in the full forward pass.
Prompt tokens are processed in one pass, and only the last position is read out; each new token then runs one decoding step.
In float64 on CPU, the cached model reproduces the log-probabilities of the full forward pass to within $10^{-9}$ at every position, for plain models with one to three loops and for mixtures with $K = 2$ and 3.

\paragraph{Benchmark.}
We time greedy decoding of 128 new tokens after a 128-token prompt, in bf16 on one NVIDIA A100-SXM4-80GB GPU, with random weights, since the speed does not depend on their values.
Each decoding step is captured once as a CUDA graph and replayed, which removes Python and kernel-launch overhead; plain eager PyTorch gives the same ratios at batch size one (\cref{tab:generation}).
We compare each $L$-loop mixture with the plain $(L+1)$-loop model, the add-a-loop pairs of the main text.
At batch size 128 the mixture uses about 1\,GB more peak memory than the plain model, for its larger working buffers, while the key-value caches are the same size.

\begin{table}[!htbp]
\centering
\caption{\textbf{Generation speed of the $L$-loop mixture relative to the plain $(L{+}1)$-loop model.} Time per decoding step at batch size 1 (ms; mixture / plain), then the mixture's time divided by the plain model's at each batch size (below 1 = mixture faster), with CUDA graphs unless marked \emph{eager}. \emph{Prefill}: a 1{,}024-token prompt at batch size 8. Memory at batch size 128: key-value cache and peak GPU memory (GB; mixture / plain).}
\label{tab:generation}
\footnotesize
\setlength{\tabcolsep}{3.6pt}
\begin{tabular}{@{}llrrrrrrrrr@{}}
\toprule
 & & & \multicolumn{4}{c}{Time ratio at batch size} & & & \multicolumn{2}{c}{Memory, batch 128 (GB)} \\
\cmidrule(lr){4-7}\cmidrule(l){10-11}
Model & Loops & ms/token, batch 1 & 1 & 8 & 32 & 128 & 1, eager & Prefill & KV cache & peak \\
\midrule
150M & 2 vs 3 & 1.01 / 1.25 & 0.81 & 0.80 & 0.91 & 1.20 & 0.79 & 1.02 & 1.69 / 1.69 & 3.9 / 2.9 \\
 & 3 vs 4 & 1.38 / 1.61 & 0.86 & 0.84 & 0.93 & 1.15 & 0.84 & 1.01 & 2.25 / 2.25 & 4.5 / 3.5 \\
\addlinespace[2pt]
250M & 2 vs 3 & 1.75 / 2.33 & 0.75 & 0.76 & 0.84 & 1.05 & 0.73 & 1.00 & 3.38 / 3.38 & 5.8 / 4.9 \\
 & 3 vs 4 & 2.47 / 3.04 & 0.81 & 0.81 & 0.88 & 1.04 & 0.80 & 1.00 & 4.50 / 4.50 & 6.9 / 6.0 \\
\addlinespace[2pt]
500M & 2 vs 3 & 3.93 / 5.54 & 0.71 & 0.72 & 0.79 & 0.95 & 0.69 & 0.99 & 8.44 / 8.44 & 11.3 / 10.5 \\
 & 3 vs 4 & 5.75 / 7.32 & 0.78 & 0.79 & 0.84 & 0.96 & 0.77 & 1.00 & 11.25 / 11.25 & 14.1 / 13.3 \\
\bottomrule
\end{tabular}
\end{table}

\newpage
\section{Full Results for Two, Three and Four Branches}
\label{app:fullgrid}

\begin{figure*}[h]
\centering
\includegraphics[width=\textwidth]{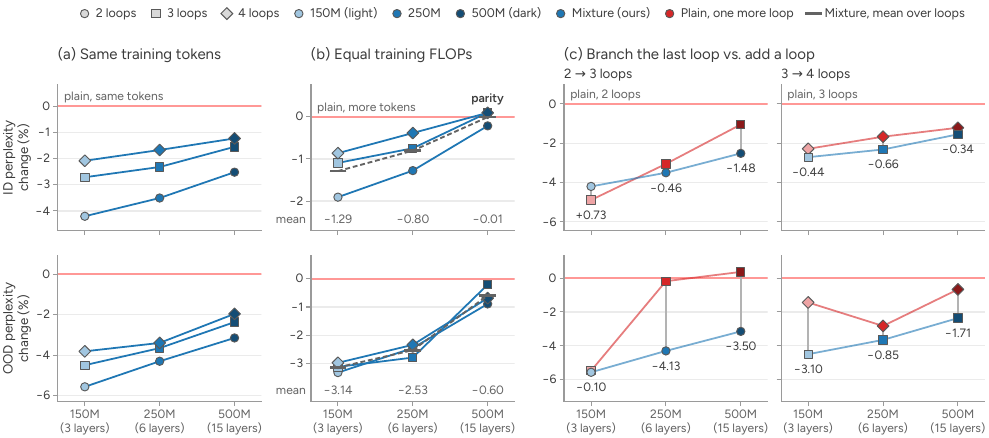}
\caption{\textbf{With depth, the mixture's edge over plain training narrows, but its edge over an extra loop holds.}
Perplexity change ($K{=}2$; negative = better) relative to (a)~plain on the same tokens, (b)~plain trained to equal FLOPs, and (c)~the plain $L$-loop model, with one more loop in red; labels in (c) give the mixture vs.\ one more loop.}
\label{fig:scaling}
\end{figure*}

\begin{figure*}[t]
\centering
\includegraphics[width=\textwidth]{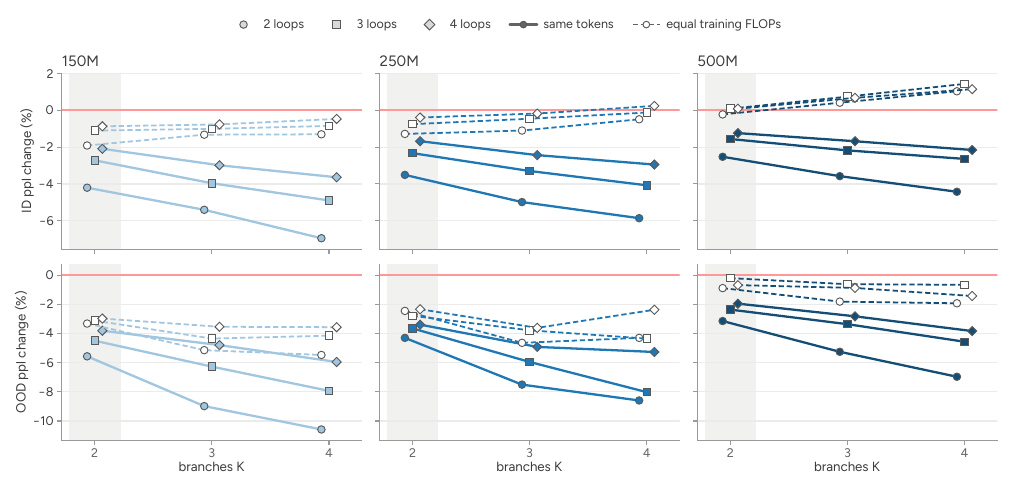}
\caption{\textbf{More branches help per token; per FLOP, $K{=}2$ is best in distribution.}
Perplexity change vs.\ plain with the same loops, against $K$, at same tokens (solid) and equal training FLOPs (dashed).
Top: ID; bottom: OOD. Negative = mixture better.}
\label{fig:kgrid}
\end{figure*}

\Cref{tab:fullgrid} lists absolute perplexities and changes for all 27 main-series mixtures, and \cref{fig:kgrid} plots the changes against $K$.
\Cref{fig:scaling} plots the $K = 2$ results of \cref{tab:main} against model size.

\begin{table*}[!htbp]
\centering
\caption{\textbf{Full main-series results for $K{=}2$, 3 and 4.} Perplexity of the plain model at 10B tokens and at equal training FLOPs and of the mixture, with the mixture's changes in \%. Negative = mixture better; bold: lowest perplexity.}
\label{tab:fullgrid}
\footnotesize
\setlength{\tabcolsep}{4pt}
\begin{tabular}{@{}ccrrrrrrrrrrrr@{}}
\toprule
 & & \multicolumn{6}{c}{Perplexity} & \multicolumn{6}{c}{Mixture vs.\ plain (\%)} \\
\cmidrule(lr){3-8}\cmidrule(l){9-14}
 & & \multicolumn{2}{c}{Plain, 10B tok.} & \multicolumn{2}{c}{Plain, eq.\ FLOPs} & \multicolumn{2}{c}{Mixture, 10B tok.} & \multicolumn{2}{c}{Same tokens} & \multicolumn{2}{c}{Equal FLOPs} & \multicolumn{2}{c}{vs.\ $L{+}1$ loops} \\
\cmidrule(lr){3-4}\cmidrule(lr){5-6}\cmidrule(lr){7-8}\cmidrule(lr){9-10}\cmidrule(lr){11-12}\cmidrule(l){13-14}
$L$ & $K$ & ID & OOD & ID & OOD & ID & OOD & ID & OOD & ID & OOD & ID & OOD \\
\midrule
\multicolumn{14}{@{}l}{\textit{150M (3$\times$1536)}} \\
2 & 2 & 27.07 & 27.84 & 26.43 & 27.19 & \textbf{\boldmath 25.93} & \textbf{\boldmath 26.29} & $-$4.20 & $-$5.57 & $-$1.91 & $-$3.32 & $+$0.73 & $-$0.10 \\
 & 3 &  &  & 25.95 & 26.71 & \textbf{\boldmath 25.60} & \textbf{\boldmath 25.34} & $-$5.41 & $-$8.98 & $-$1.32 & $-$5.14 & $-$0.54 & $-$3.71 \\
 & 4 &  &  & 25.52 & 26.33 & \textbf{\boldmath 25.19} & \textbf{\boldmath 24.89} & $-$6.95 & $-$10.58 & $-$1.30 & $-$5.47 & $-$2.16 & $-$5.40 \\
\addlinespace[2pt]
3 & 2 & 25.74 & 26.31 & 25.32 & 25.94 & \textbf{\boldmath 25.04} & \textbf{\boldmath 25.13} & $-$2.71 & $-$4.50 & $-$1.09 & $-$3.12 & $-$0.44 & $-$3.10 \\
 & 3 &  &  & 24.97 & 25.78 & \textbf{\boldmath 24.72} & \textbf{\boldmath 24.66} & $-$3.96 & $-$6.27 & $-$1.00 & $-$4.35 & $-$1.71 & $-$4.90 \\
 & 4 &  &  & 24.69 & 25.28 & \textbf{\boldmath 24.48} & \textbf{\boldmath 24.23} & $-$4.90 & $-$7.93 & $-$0.84 & $-$4.15 & $-$2.67 & $-$6.59 \\
\addlinespace[2pt]
4 & 2 & 25.15 & 25.93 & 24.84 & 25.71 & \textbf{\boldmath 24.63} & \textbf{\boldmath 24.95} & $-$2.09 & $-$3.81 & $-$0.86 & $-$2.98 & -- & -- \\
 & 3 &  &  & 24.59 & 25.60 & \textbf{\boldmath 24.40} & \textbf{\boldmath 24.69} & $-$2.98 & $-$4.80 & $-$0.76 & $-$3.54 & -- & -- \\
 & 4 &  &  & 24.35 & 25.29 & \textbf{\boldmath 24.24} & \textbf{\boldmath 24.39} & $-$3.63 & $-$5.95 & $-$0.46 & $-$3.57 & -- & -- \\
\midrule
\multicolumn{14}{@{}l}{\textit{250M (6$\times$1536)}} \\
2 & 2 & 22.58 & 23.18 & 22.07 & 22.74 & \textbf{\boldmath 21.79} & \textbf{\boldmath 22.19} & $-$3.51 & $-$4.30 & $-$1.28 & $-$2.46 & $-$0.46 & $-$4.13 \\
 & 3 &  &  & 21.70 & 22.49 & \textbf{\boldmath 21.46} & \textbf{\boldmath 21.44} & $-$4.98 & $-$7.51 & $-$1.09 & $-$4.64 & $-$1.99 & $-$7.34 \\
 & 4 &  &  & 21.36 & 22.14 & \textbf{\boldmath 21.26} & \textbf{\boldmath 21.19} & $-$5.86 & $-$8.59 & $-$0.48 & $-$4.30 & $-$2.89 & $-$8.43 \\
\addlinespace[2pt]
3 & 2 & 21.89 & 23.14 & 21.55 & 22.94 & \textbf{\boldmath 21.39} & \textbf{\boldmath 22.30} & $-$2.32 & $-$3.65 & $-$0.75 & $-$2.79 & $-$0.66 & $-$0.85 \\
 & 3 &  &  & 21.27 & 22.62 & \textbf{\boldmath 21.17} & \textbf{\boldmath 21.76} & $-$3.29 & $-$5.95 & $-$0.45 & $-$3.78 & $-$1.65 & $-$3.22 \\
 & 4 &  &  & 21.03 & 22.25 & \textbf{\boldmath 21.00} & \textbf{\boldmath 21.28} & $-$4.07 & $-$8.02 & $-$0.11 & $-$4.35 & $-$2.44 & $-$5.34 \\
\addlinespace[2pt]
4 & 2 & 21.53 & 22.49 & 21.25 & 22.24 & \textbf{\boldmath 21.17} & \textbf{\boldmath 21.72} & $-$1.67 & $-$3.39 & $-$0.39 & $-$2.34 & -- & -- \\
 & 3 &  &  & 21.04 & 22.18 & \textbf{\boldmath 21.00} & \textbf{\boldmath 21.38} & $-$2.43 & $-$4.92 & $-$0.17 & $-$3.62 & -- & -- \\
 & 4 &  &  & \textbf{\boldmath 20.84} & 21.82 & 20.89 & \textbf{\boldmath 21.30} & $-$2.94 & $-$5.27 & $+$0.25 & $-$2.37 & -- & -- \\
\midrule
\multicolumn{14}{@{}l}{\textit{500M (15$\times$1536)}} \\
2 & 2 & 18.58 & 19.14 & 18.15 & 18.70 & \textbf{\boldmath 18.11} & \textbf{\boldmath 18.53} & $-$2.52 & $-$3.15 & $-$0.22 & $-$0.89 & $-$1.48 & $-$3.50 \\
 & 3 &  &  & \textbf{\boldmath 17.84} & 18.46 & 17.92 & \textbf{\boldmath 18.13} & $-$3.57 & $-$5.26 & $+$0.42 & $-$1.82 & $-$2.55 & $-$5.60 \\
 & 4 &  &  & \textbf{\boldmath 17.58} & 18.15 & 17.76 & \textbf{\boldmath 17.80} & $-$4.42 & $-$6.97 & $+$1.04 & $-$1.93 & $-$3.41 & $-$7.31 \\
\addlinespace[2pt]
3 & 2 & 18.39 & 19.21 & \textbf{\boldmath 18.08} & 18.79 & 18.10 & \textbf{\boldmath 18.75} & $-$1.55 & $-$2.36 & $+$0.10 & $-$0.21 & $-$0.34 & $-$1.71 \\
 & 3 &  &  & \textbf{\boldmath 17.85} & 18.68 & 17.99 & \textbf{\boldmath 18.56} & $-$2.17 & $-$3.36 & $+$0.75 & $-$0.62 & $-$0.97 & $-$2.71 \\
 & 4 &  &  & \textbf{\boldmath 17.65} & 18.45 & 17.90 & \textbf{\boldmath 18.33} & $-$2.64 & $-$4.57 & $+$1.44 & $-$0.67 & $-$1.44 & $-$3.93 \\
\addlinespace[2pt]
4 & 2 & 18.16 & 19.08 & \textbf{\boldmath 17.92} & 18.83 & 17.94 & \textbf{\boldmath 18.70} & $-$1.23 & $-$1.96 & $+$0.09 & $-$0.69 & -- & -- \\
 & 3 &  &  & \textbf{\boldmath 17.74} & 18.70 & 17.86 & \textbf{\boldmath 18.54} & $-$1.68 & $-$2.82 & $+$0.69 & $-$0.88 & -- & -- \\
 & 4 &  &  & \textbf{\boldmath 17.57} & 18.61 & 17.77 & \textbf{\boldmath 18.35} & $-$2.15 & $-$3.84 & $+$1.16 & $-$1.43 & -- & -- \\
\bottomrule
\end{tabular}
\end{table*}

\paragraph{Equal tokens.}
At the same 10B tokens, every one of the 27 mixtures improves both ID and OOD perplexity, and the gain grows with every added branch.
Averaged over loop counts, the ID change at $K = 2$, 3 and 4 is $-3.00\%$, $-4.12\%$ and $-5.16\%$ at 150M, $-2.50\%$, $-3.57\%$ and $-4.29\%$ at 250M, and $-1.77\%$, $-2.47\%$ and $-3.07\%$ at 500M.

\paragraph{Equal training compute.}
Each extra branch adds one loop pass and one readout to every training step.
On in-distribution text, this cost outweighs the extra gain.
The equal-FLOP ID gain shrinks as $K$ grows in all nine size and loop settings.
Averaged over loop counts, the change at $K = 2$, 3 and 4 is $-1.29\%$, $-1.03\%$ and $-0.87\%$ at 150M, $-0.80\%$, $-0.57\%$ and $-0.12\%$ at 250M, and $-0.01\%$, $+0.62\%$ and $+1.21\%$ at 500M, where three or four branches lose to the plain model.
Over all 27 cells, the mixture improves equal-FLOP ID perplexity in 18. Eight of the nine others are at 500M, the two near-ties at $K = 2$ and all six cells with $K \ge 3$; the ninth is the 250M model with 4 loops and $K = 4$, at $+0.25\%$.

Out of distribution the ranking reverses.
The mixture improves equal-FLOP OOD perplexity in all 27 cells, and in every setting $K = 3$ or 4 gives a larger gain than $K = 2$.
The averages over loop counts are $-3.14\%$, $-4.34\%$ and $-4.40\%$ at 150M, $-2.53\%$, $-4.01\%$ and $-3.68\%$ at 250M, and $-0.60\%$, $-1.11\%$ and $-1.34\%$ at 500M.
Two branches are thus the efficient choice for in-distribution perplexity, while more branches buy larger out-of-distribution gains per FLOP.

\paragraph{Against an extra loop.}
With three or four branches, an $L$-loop mixture beats the plain $(L+1)$-loop model on both ID and OOD text in all 12 settings.
This comparison is not compute-matched.
Such a mixture costs 1.25 to 1.69 times the training FLOPs per token of the deeper plain model, against at most 1.009 times for $K = 2$, so the main text makes the add-a-loop comparison only at $K = 2$.

\clearpage
\section{A Grown Reference for Adding a Loop}
\label{app:grown}

The plain $(L+1)$-loop model of the main add-a-loop comparison trains from scratch and weights its final prediction by $2/(L+2)$, while the $L$-loop mixture continues the plain $L$-loop model from its 2B-token checkpoint and weights its mixed prediction by $2/(L+1)$.
The grown reference removes both differences.
It starts from the same 2B-token checkpoint of the plain $L$-loop model as the mixture, with its weights, optimizer state and learning-rate schedule, and simply runs one more loop of the shared block from then on.
Its final prediction gets weight $2/(L+1)$ and the $L$ earlier ones share the rest progressively: $(1/9, 2/9, 2/3)$ for three loops and $(1/12, 1/6, 1/4, 1/2)$ for four.
It trains on the same tokens in the same order to 10B tokens, with the same training FLOPs as the mixture up to the mixture's small offset network and gate.
\Cref{tab:grown} compares it with the mixture and with the plain model trained from scratch.

\begin{table}[!htbp]
\centering
\caption{\textbf{The final-loop mixture also beats a plain model grown to $L{+}1$ loops from the same checkpoint with the same final-loss weight.} Perplexity at 10B tokens of the $L$-loop $K{=}2$ mixture, the plain $(L{+}1)$-loop model grown from the mixture's 2B-token starting point (\emph{grown}), and the plain $(L{+}1)$-loop model trained from scratch (\emph{scratch}, as in \cref{tab:main}); changes in \% (negative = mixture better).}
\label{tab:grown}
\small
\setlength{\tabcolsep}{4.2pt}
\begin{tabular}{@{}llrrrrrrrrrr@{}}
\toprule
 & & \multicolumn{3}{c}{ID perplexity} & \multicolumn{3}{c}{OOD perplexity} & \multicolumn{2}{c}{Mixture vs grown} & \multicolumn{2}{c}{Mixture vs scratch} \\
\cmidrule(lr){3-5}\cmidrule(lr){6-8}\cmidrule(lr){9-10}\cmidrule(l){11-12}
Model & Loops & mixture & grown & scratch & mixture & grown & scratch & ID \% & OOD \% & ID \% & OOD \% \\
\midrule
150M & 2 vs 3 & 25.93 & 25.97 & 25.74 & 26.29 & 26.81 & 26.31 & $-$0.16 & $-$1.95 & $+$0.73 & $-$0.10 \\
 & 3 vs 4 & 25.04 & 25.17 & 25.15 & 25.13 & 25.73 & 25.93 & $-$0.50 & $-$2.34 & $-$0.44 & $-$3.10 \\
\addlinespace[2pt]
250M & 2 vs 3 & 21.79 & 22.00 & 21.89 & 22.19 & 22.80 & 23.14 & $-$0.96 & $-$2.71 & $-$0.46 & $-$4.13 \\
 & 3 vs 4 & 21.39 & 21.55 & 21.53 & 22.30 & 22.57 & 22.49 & $-$0.75 & $-$1.21 & $-$0.66 & $-$0.85 \\
\bottomrule
\end{tabular}
\end{table}

\clearpage
\section{Controls at 150M and 250M, and Placement at 150M}
\label{app:controls}

The controls test which parts of the final-loop mixture matter.
We run each component control at 150M and at 250M, and the placement study at 150M only, to keep its cost manageable.
Compute constraints kept us from running the controls at 500M.
Every variant uses the same code, starts from the same 2B-token checkpoint of the plain $L$-loop model, and trains to 10B tokens on the same data with the same schedule.
\Cref{tab:controls} gives the controls and \cref{tab:placement} the placement study.

\begin{table}[h]
\caption{\textbf{Component controls at 150M and 250M.} Training and inference cost relative to the plain $L$-loop model, and perplexity change in \% (negative = better) against the plain model at the same tokens and at the variant's own training FLOPs. $K = 2$ for every mixture; the single learned offset has one branch.}
\label{tab:controls}
\centering
\small
\begin{tabular}{@{}lllrrrrrr@{}}
\toprule
 & & & \multicolumn{2}{c}{Cost} & \multicolumn{2}{c}{Same tokens} & \multicolumn{2}{c}{Equal FLOPs} \\
\cmidrule(lr){4-5}\cmidrule(lr){6-7}\cmidrule(l){8-9}
Model & $L$ & Variant & Train & Infer & ID \% & OOD \% & ID \% & OOD \% \\
\midrule
150M & 2 & \textbf{Final-loop mixture (ours)} & 1.51 & 1.67 & $-$4.20 & $-$5.57 & $-$1.91 & $-$3.32 \\
 &  & Uniform gate & 1.51 & 1.67 & $-$3.43 & $-$5.59 & $-$1.11 & $-$3.35 \\
 &  & Frozen random offsets & 1.51 & 1.67 & $-$2.57 & $-$3.77 & $-$0.23 & $-$1.49 \\
 &  & Single learned offset & 1.01 & 1.02 & $-$1.15 & $-$0.90 & $-$1.08 & $-$0.80 \\
 &  & Readout mixture & 1.24 & 1.32 & $-$1.66 & $-$2.66 & $-$0.39 & $-$0.82 \\
\addlinespace[2pt]
 & 3 & \textbf{Final-loop mixture (ours)} & 1.34 & 1.49 & $-$2.71 & $-$4.50 & $-$1.09 & $-$3.12 \\
 &  & Uniform gate & 1.34 & 1.49 & $-$2.34 & $-$3.21 & $-$0.71 & $-$1.82 \\
 &  & Frozen random offsets & 1.34 & 1.49 & $-$0.17 & $-$0.33 & $+$1.49 & $+$1.11 \\
 &  & Single learned offset & 1.01 & 1.01 & $-$0.63 & $-$0.56 & $-$0.63 & $-$0.56 \\
 &  & Readout mixture & 1.16 & 1.23 & $-$1.18 & $-$1.92 & $-$0.35 & $-$1.52 \\
\addlinespace[2pt]
 & 4 & \textbf{Final-loop mixture (ours)} & 1.26 & 1.39 & $-$2.09 & $-$3.81 & $-$0.86 & $-$2.98 \\
 &  & Uniform gate & 1.26 & 1.39 & $-$1.66 & $-$2.90 & $-$0.44 & $-$2.06 \\
 &  & Frozen random offsets & 1.26 & 1.39 & $-$0.15 & $-$0.10 & $+$1.10 & $+$0.77 \\
 &  & Single learned offset & 1.01 & 1.01 & $-$0.50 & $-$0.69 & $-$0.50 & $-$0.69 \\
 &  & Readout mixture & 1.12 & 1.18 & $-$1.30 & $-$2.64 & $-$0.67 & $-$2.49 \\
\midrule
250M & 2 & \textbf{Final-loop mixture (ours)} & 1.51 & 1.60 & $-$3.51 & $-$4.30 & $-$1.28 & $-$2.46 \\
 &  & Uniform gate & 1.51 & 1.60 & $-$3.12 & $-$3.75 & $-$0.88 & $-$1.90 \\
 &  & Frozen random offsets & 1.51 & 1.60 & $-$1.92 & $-$3.17 & $+$0.35 & $-$1.30 \\
 &  & Single learned offset & 1.01 & 1.01 & $-$0.44 & $-$0.13 & $-$0.44 & $-$0.13 \\
 &  & Readout mixture & 1.16 & 1.18 & $-$1.10 & $-$1.76 & $-$0.22 & $-$0.95 \\
\addlinespace[2pt]
 & 3 & \textbf{Final-loop mixture (ours)} & 1.34 & 1.42 & $-$2.32 & $-$3.65 & $-$0.75 & $-$2.79 \\
 &  & Uniform gate & 1.34 & 1.42 & $-$1.94 & $-$3.29 & $-$0.36 & $-$2.42 \\
 &  & Frozen random offsets & 1.34 & 1.42 & $-$0.17 & $-$0.38 & $+$1.44 & $+$0.51 \\
 &  & Single learned offset & 1.01 & 1.01 & $-$0.27 & $-$0.39 & $-$0.27 & $-$0.39 \\
 &  & Readout mixture & 1.11 & 1.13 & $-$1.13 & $-$2.52 & $-$0.48 & $-$1.95 \\
\addlinespace[2pt]
 & 4 & \textbf{Final-loop mixture (ours)} & 1.25 & 1.33 & $-$1.67 & $-$3.39 & $-$0.39 & $-$2.34 \\
 &  & Uniform gate & 1.25 & 1.33 & $-$1.34 & $-$2.92 & $-$0.05 & $-$1.86 \\
 &  & Frozen random offsets & 1.25 & 1.33 & $-$0.14 & $-$0.30 & $+$1.17 & $+$0.78 \\
 &  & Single learned offset & 1.00 & 1.01 & $-$0.24 & $-$0.37 & $-$0.24 & $-$0.37 \\
 &  & Readout mixture & 1.08 & 1.10 & $-$0.66 & $-$1.57 & $-$0.12 & $-$1.65 \\
\bottomrule
\end{tabular}
\end{table}

\paragraph{Definitions.}
\begin{itemize}
  \item \emph{Final-loop mixture (ours)}: the method of \cref{sec:method}. At $K = 2$ it adds 4.72M parameters.
  \item \emph{Uniform gate}: the gate is removed, and every branch keeps the fixed weight $1/K$. The offsets are learned as in our method.
  \item \emph{Frozen offsets}: the offset network, including its norm, keeps its random initialization with RMS 0.1 and receives no gradient. Only the gate's 3,074 parameters are added to what is trained. The second branch thus starts from a fixed random function of the state.
  \item \emph{Single learned offset}: one branch and no gate. The last loop runs once, from $\h + \bm{\delta}(\h)$. The offset network is the same as ours, but $W_{\mathrm{out}}$ starts at zero, so the model starts exactly as the plain model. It adds the same parameters as our method at about 1.01 times the plain model's cost, so it tests whether the gain comes from the extra parameters.
  \item \emph{Readout mixture}: the last loop runs once, producing $\bm{o}$. The branches are $\bm{o}$ and $\bm{o} + \bm{\delta}_k(\bm{o})$, with offsets and gate computed from $\RMSNorm_g(\bm{o})$; each branch is read out by the shared norm and embedding, and the branches are mixed as in \cref{eq:mix}. This is a mixture of softmaxes \citep{yang2018breaking} built from our offset network and gate, so it differs from our method only in where the branches split. Each extra branch costs one readout and no loop.
  \item \emph{Branch after loop 1} (three loops only): the offsets and gate act on the state after loop 1, and each branch reruns loops 2 and 3. The loop-2 readout is the plain branch's, and only the final prediction is a mixture. Each extra branch costs two loop passes and one readout.
\end{itemize}

\paragraph{Equal-compute references.}
Each variant is compared at equal FLOPs with the plain run continued to that variant's own training FLOPs, by the rule of \cref{app:flops}.
Where no evaluated plain checkpoint lies within 1\% of the target, we interpolate the plain loss linearly in tokens between the two neighbouring checkpoints.
Predicting each plain checkpoint past 10B tokens from its two neighbours in this way is off by at most 0.13\% in ID and 0.70\% in OOD perplexity.
At 250M every control lies within 1\% of an evaluated plain checkpoint, so none is interpolated.

\paragraph{Learned offsets are necessary.}
Frozen random offsets keep 61\% of our method's same-token ID gain at two loops at 150M and 55\% at 250M, but only 6--8\% at three and four loops.
There they lose to the plain model at equal FLOPs at both sizes, by 1.10\% to 1.49\% in ID perplexity, and at 250M they also lose in ID at two loops, by 0.35\%.

Random offsets are smaller than learned ones.
At 150M, starting from RMS 0.1, our learned offsets grew to RMS 0.30, 0.61 and 0.90 at two, three and four loops, which is 57--65\% of the RMS of the state they shift, while frozen offsets stay at 7--17\% of it.
When the pilots of \cref{app:naive} instead learned the spread of random nudges under the likelihood of their uniform mixture, it stayed near 0.20, below its starting value of 0.25, so this loss does not favour larger random offsets.

\paragraph{The gate and the parameters.}
A uniform gate keeps 80--89\% of the same-token ID gain.
At equal FLOPs, the learned gate is better on ID text at every loop count and size, and on OOD text everywhere except at 150M with two loops, where the two tie at $-3.32\%$ for ours and $-3.35\%$ for the uniform gate.
A single learned offset, with the same added parameters and almost no added compute, gets 23--27\% of our same-token ID gain at 150M and 12--14\% at 250M.
At equal FLOPs, where its low cost counts in its favour, it keeps 57--58\% of our ID gain at 150M and 34--61\% at 250M, but only 5--24\% of our OOD gain, and it trails our method at every loop count and size.
Most of the gain therefore comes from mixing two branches, not from the parameters of the offset network.

\paragraph{Rerunning the last loop beats mixing at the readout.}
At equal tokens, the readout mixture lowers ID perplexity by 1.18--1.66\% at 150M and 0.66--1.13\% at 250M, against 2.09--4.20\% and 1.67--3.51\% for our method.
At equal FLOPs it gains 0.35--0.67\% at 150M and 0.12--0.48\% at 250M, against 0.86--1.91\% and 0.39--1.28\%, so the gap is present at every loop count and size.
Both variants mix several softmaxes and so escape the rank limit of a single softmax \citep{yang2018breaking}.
Since they share the offset network and gate, the extra pass of the last loop accounts for the difference.

\begin{table*}[!htbp]
\centering
\caption{\textbf{Where to branch (150M, 3 loops).} \emph{Train}, \emph{Infer}: FLOPs per token relative to plain. Same-token and equal-FLOP changes vs.\ plain; head-to-head: each alternative vs.\ our placement at equal training compute, positive = ours better; bold: best at equal FLOPs.}
\label{tab:placement}
\footnotesize
\setlength{\tabcolsep}{5pt}
\begin{tabular}{@{}clrrrrrrrr@{}}
\toprule
 & & & & \multicolumn{2}{c}{Same tokens (\%)} & \multicolumn{2}{c}{Equal FLOPs (\%)} & \multicolumn{2}{c}{Head-to-head (\%)} \\
\cmidrule(lr){5-6}\cmidrule(lr){7-8}\cmidrule(l){9-10}
$K$ & Branch site & Train & Infer & ID & OOD & ID & OOD & ID & OOD \\
\midrule
2 & At the readout & 1.162 & 1.233 & $-$1.18 & $-$1.92 & $-$0.35 & $-$1.52 & $+$0.29 & $+$0.88 \\
 & Before the last loop (ours) & 1.343 & 1.493 & $-$2.71 & $-$4.50 & $-$1.09 & \textbf{\boldmath $-$3.12} & \multicolumn{1}{c}{ref.} & \multicolumn{1}{c}{ref.} \\
 & After loop 1 & 1.523 & 1.753 & $-$3.71 & $-$4.96 & \textbf{\boldmath $-$1.36} & $-$3.04 & $+$0.24 & $+$1.21 \\
\midrule
3 & At the readout & 1.319 & 1.459 & $-$1.92 & $-$3.37 & $-$0.40 & $-$2.05 & $-$0.61 & $-$0.04 \\
 & Before the last loop (ours) & 1.681 & 1.980 & $-$3.96 & $-$6.27 & $-$1.00 & $-$4.35 & \multicolumn{1}{c}{ref.} & \multicolumn{1}{c}{ref.} \\
 & After loop 1 & 2.042 & 2.500 & $-$5.28 & $-$8.07 & \textbf{\boldmath $-$1.20} & \textbf{\boldmath $-$4.49} & $+$0.64 & $+$0.80 \\
\midrule
4 & At the readout & 1.476 & 1.686 & $-$2.42 & $-$3.90 & $-$0.26 & $-$2.21 & $-$1.12 & $+$0.08 \\
 & Before the last loop (ours) & 2.019 & 2.466 & $-$4.90 & $-$7.93 & $-$0.84 & $-$4.15 & \multicolumn{1}{c}{ref.} & \multicolumn{1}{c}{ref.} \\
 & After loop 1 & 2.561 & 3.246 & $-$6.54 & $-$10.27 & \textbf{\boldmath $-$0.93} & \textbf{\boldmath $-$5.68} & $+$0.84 & $+$0.68 \\
\bottomrule
\end{tabular}
\end{table*}

\paragraph{Where to branch.}
\Cref{tab:placement} compares three branch sites at three loops.
Its head-to-head columns fix the training budget.
Each alternative is compared with our placement at the same training FLOPs, using our run's earlier checkpoints when the alternative is cheaper and the alternative's earlier checkpoints when it is costlier.
Branching after loop 1 is taken where it has spent our 10B-token budget, at 9.05, 8.58 and 8.31B tokens for $K = 2$, 3 and 4, and our run is taken where it has spent the readout mixture's budget, at 8.92, 8.28 and 7.85B tokens.
At $K = 2$, the setting we use, branching before the last loop wins all four head-to-heads.
Branching after loop 1 is worse by 0.24\% on ID and 1.21\% on OOD text, and the readout mixture by 0.29\% and 0.88\%.
Branching after loop 1 also costs more at inference: 1.75 times the plain model, against 1.49 times for ours.

With more branches the picture is mixed, and we report it as it is.
At $K = 3$ and 4 the cheaper readout mixture wins the ID head-to-head, by 0.61\% and 1.12\%.
Our placement ties it on OOD text at $K = 3$, a difference of 0.04 points, and wins at $K = 4$, by 0.08 points.
Branching after loop 1 loses to ours at every $K$, on both metrics.
The winners are the same when the budgets are matched by exact interpolation instead of the nearest checkpoint.

\paragraph{Two kinds of equal-compute comparison.}
The equal-FLOP columns of \cref{tab:placement} answer a different question.
They compare each variant with a plain model trained to that variant's own budget, so a costlier variant faces a plain model trained on more tokens.
By that measure, branching after loop 1 shows the largest ID gain at every $K$, for example $-1.36\%$ against $-1.09\%$ for ours at $K = 2$.
These numbers are measured at different budgets and do not rank the placements at a fixed one; the head-to-head does.

\clearpage
\section{Deep Versus Wide Models}
\label{app:widedeep}

\paragraph{Setup.}
A 150M model can grow by widening its block or by deepening it.
The wide models keep three layers and widen them to 2048 (250M wide) or 3072 (500M wide).
The deep models of the main text keep width 1536 and use 6 or 15 layers.
Each pair is matched on parameters, with deep-to-wide ratios of 0.975 and 1.019, not on FLOPs.
Counting attention and the readouts after every loop, the deep model costs 1.3\% less training compute per token than its wide partner at 250M and 4.6\% more at 500M.
The wide models use the same recipe, branch point and evaluation as the main series.

\begin{figure*}[h]
\centering
\includegraphics[width=\textwidth]{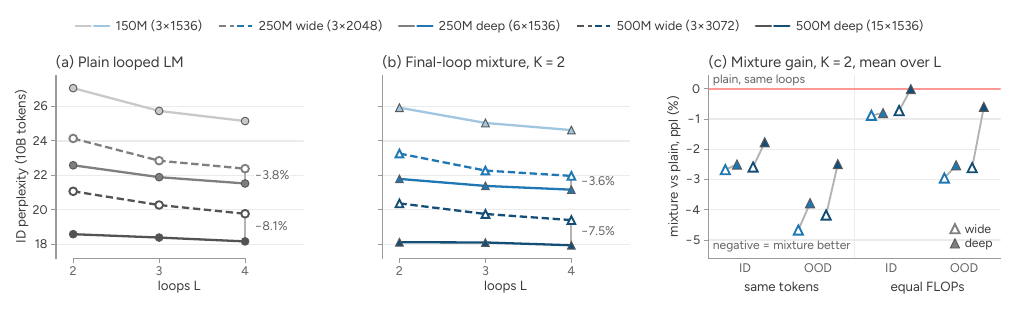}
\caption{\textbf{Deep beats wide at matched parameters; deep mixtures are best overall.}
ID perplexity after 10B tokens for (a)~plain models and (b)~$K{=}2$ mixtures; solid: deep, dashed: wide.
(c)~Mixture vs.\ plain; negative = mixture better.}
\label{fig:wide_deep}
\end{figure*}

\begin{table*}[!htbp]
\centering
\caption{\textbf{Deep models beat wide ones at the same parameter count} ($K{=}2$, 10B tokens). Wide: 3 layers of width 2048 or 3072; deep: width 1536, 6 or 15 layers. Bold: lower perplexity of each pair; \emph{deep/wide}: relative training cost.}
\label{tab:widedeep}
\footnotesize
\setlength{\tabcolsep}{3.8pt}
\begin{tabular}{@{}lrcrrrrrrrrrr@{}}
\toprule
 & & & \multicolumn{2}{c}{Train GFLOPs/tok.} & \multicolumn{2}{c}{Plain ppl} & \multicolumn{2}{c}{Mixture ppl} & \multicolumn{2}{c}{Same tokens (\%)} & \multicolumn{2}{c}{Equal FLOPs (\%)} \\
\cmidrule(lr){4-5}\cmidrule(lr){6-7}\cmidrule(lr){8-9}\cmidrule(lr){10-11}\cmidrule(l){12-13}
Model & Params (M) & $L$ & plain & deep/wide & ID & OOD & ID & OOD & ID & OOD & ID & OOD \\
\midrule
250M wide (3$\times$2048) & 257.1 & 2 & 3.16 & -- & 24.14 & 25.39 & 23.27 & 23.78 & $-$3.64 & $-$6.36 & $-$1.15 & $-$4.22 \\
 &  & 3 & 4.74 & -- & 22.85 & 23.80 & 22.28 & 22.88 & $-$2.51 & $-$3.88 & $-$0.87 & $-$2.29 \\
 &  & 4 & 6.32 & -- & 22.39 & 23.37 & 21.97 & 22.49 & $-$1.88 & $-$3.77 & $-$0.61 & $-$2.34 \\
\addlinespace[2pt]
250M deep (6$\times$1536) & 250.6 & 2 & 3.12 & 0.987 & \textbf{\boldmath 22.58} & \textbf{\boldmath 23.18} & \textbf{\boldmath 21.79} & \textbf{\boldmath 22.19} & $-$3.51 & $-$4.30 & $-$1.28 & $-$2.46 \\
 &  & 3 & 4.68 & 0.987 & \textbf{\boldmath 21.89} & \textbf{\boldmath 23.14} & \textbf{\boldmath 21.39} & \textbf{\boldmath 22.30} & $-$2.32 & $-$3.65 & $-$0.75 & $-$2.79 \\
 &  & 4 & 6.24 & 0.987 & \textbf{\boldmath 21.53} & \textbf{\boldmath 22.49} & \textbf{\boldmath 21.17} & \textbf{\boldmath 21.72} & $-$1.67 & $-$3.39 & $-$0.39 & $-$2.34 \\
\midrule
500M wide (3$\times$3072) & 501.2 & 2 & 6.13 & -- & 21.07 & 22.60 & 20.37 & 21.52 & $-$3.33 & $-$4.82 & $-$0.83 & $-$2.60 \\
 &  & 3 & 9.19 & -- & 20.28 & 21.43 & 19.75 & 20.55 & $-$2.57 & $-$4.08 & $-$0.84 & $-$3.06 \\
 &  & 4 & 12.26 & -- & 19.77 & 21.09 & 19.40 & 20.32 & $-$1.86 & $-$3.62 & $-$0.49 & $-$2.16 \\
\addlinespace[2pt]
500M deep (15$\times$1536) & 510.8 & 2 & 6.41 & 1.046 & \textbf{\boldmath 18.58} & \textbf{\boldmath 19.14} & \textbf{\boldmath 18.11} & \textbf{\boldmath 18.53} & $-$2.52 & $-$3.15 & $-$0.22 & $-$0.89 \\
 &  & 3 & 9.62 & 1.046 & \textbf{\boldmath 18.39} & \textbf{\boldmath 19.21} & \textbf{\boldmath 18.10} & \textbf{\boldmath 18.75} & $-$1.55 & $-$2.36 & $+$0.10 & $-$0.21 \\
 &  & 4 & 12.82 & 1.046 & \textbf{\boldmath 18.16} & \textbf{\boldmath 19.08} & \textbf{\boldmath 17.94} & \textbf{\boldmath 18.70} & $-$1.23 & $-$1.96 & $+$0.09 & $-$0.69 \\
\bottomrule
\end{tabular}
\end{table*}

\paragraph{Deep models are better language models.}
At every loop count, the deep plain model has lower perplexity than the wide one, on ID and OOD text.
Its ID perplexity is 3.8--6.5\% lower at 250M and 8.1--11.8\% lower at 500M.
With three loops, for example, it is 21.89 against 22.85 at 250M and 18.39 against 20.28 at 500M.
On ID text the deep plain models even beat the wide mixtures, and the deep mixtures are the best models overall.
This agrees with earlier findings that deep, narrow shapes are more efficient at this scale \citep{tay2022scale,liu2024mobilellm}.

\paragraph{The mixture gains slightly more on wide models.}
The mixture's relative gain is larger on the wide model in 21 of 24 paired comparisons, over two sizes, three loop counts, ID and OOD text, and equal tokens and equal FLOPs.
Averaged over loop counts, the 250M wide mixture gains 2.67\% ID and 4.67\% OOD at equal tokens and 0.88\% and 2.95\% at equal FLOPs.
The 250M deep mixture gains 2.50\%, 3.78\%, 0.80\% and 2.53\%.
At 500M the contrast is larger: 2.59\%, 4.17\%, 0.72\% and 2.61\% for wide, against 1.77\%, 2.49\%, 0.01\% and 0.60\% for deep.
The wide mixtures also add more parameters, because the offset network grows with $d^2$: 8.4M at 250M wide and 18.9M at 500M wide, against 4.7M for the deep models.
For the comparisons with plain training, reporting the main results on deep models is therefore conservative.

\paragraph{An extra loop is worth more in a shallow block.}
The comparison with an extra loop goes the other way, as the depth argument of \cref{sec:scaling} predicts.
In a 3-layer block a third loop is worth much more: going from two to three loops lowers the plain model's ID perplexity by 5.36\% at 250M wide and 3.78\% at 500M wide, against 3.06\% and 1.05\% for the deep models.
Accordingly, the 2-loop mixture loses to the plain 3-loop model on ID text at both wide sizes, by 1.82\% and 0.47\%, and on OOD text at 500M wide, by 0.41\%.
The 3-loop mixture still beats the plain 4-loop model, by 0.49\% and 0.06\%.
Since deep models are the better models at matched parameters, the main series scales depth.

\clearpage
\section{Out-of-Distribution Evaluation}
\label{app:ood}

\paragraph{Protocol.}
Each OOD document is tokenized with the GPT-2 tokenizer, followed by an end-of-text token, and split into consecutive chunks of up to 1,025 tokens, with no overlap and no context carried between chunks.
A corpus's loss is its token-weighted mean loss.
The OOD loss is the unweighted mean of the 11 corpus losses.
Its perplexity is thus the geometric mean of the 11 perplexities, and the large C4 set does not dominate it.
The 11 corpora contain 307,907,135 tokens, scored identically for every checkpoint.

\paragraph{Corpora.}
\begin{itemize}
  \item \emph{WikiText-103} \citep{merity2017pointer}: the non-empty raw lines of the test split, which are paragraphs and section headings.
  \item \emph{C4} \citep{raffel2020exploring}: English web pages from the first two shards of the validation split.
  \item \emph{GSM8K} \citep{cobbe2021training}: test problems with their worked solutions, written as ``Question: \dots\ Answer: \dots''.
  \item \emph{DeepMind Mathematics} \citep{saxton2019analysing}: synthetic school mathematics from the first test shard of every module, in the same format.
  \item \emph{HumanEval} \citep{chen2021evaluating}: Python prompts with their canonical solutions and unit tests.
  \item \emph{CodeSearchNet} \citep{husain2019codesearchnet}: Python test functions, each preceded by its docstring.
  \item \emph{arXiv} \citep{cohan2018discourse}: full scientific articles, each followed by its abstract.
  \item \emph{CNN/DailyMail} \citep{hermann2015teaching}: news articles from the test split of version 3.0.0, each followed by its highlights.
  \item \emph{ECHR} \citep{chalkidis2019neural}: case texts of the European Court of Human Rights.
  \item \emph{PubMedQA} \citep{jin2019pubmedqa}: the 1,000 labelled examples, each a question, the labelled sections of its abstract and a long answer.
  \item \emph{XQuAD} \citep{artetxe2020cross}: Wikipedia paragraphs with questions and answers in all 12 languages, the only multilingual corpus.
\end{itemize}

\begin{figure}[h]
\centering
\includegraphics{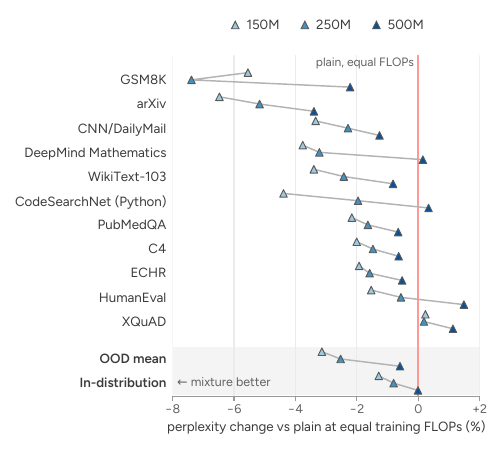}
\caption{\textbf{At equal training FLOPs, the mixture gains on 10 of 11 corpora at 150M and 250M, and on 7 at 500M.}
Perplexity change of the $K{=}2$ mixture vs.\ plain, per corpus and size, averaged over loop counts; negative = mixture better.}
\label{fig:ood_domains}
\end{figure}

\begin{table*}[!htbp]
\centering
\caption{\textbf{The mixture's OOD gains by corpus.} Perplexity change of the $K{=}2$ mixture vs.\ plain at equal FLOPs and at the same tokens, averaged over $L$; negative = mixture better. \emph{OOD mean}: change in the mean loss over 11 corpora.}
\label{tab:ood_domains}
\footnotesize
\setlength{\tabcolsep}{4pt}
\begin{tabular}{@{}lp{2.12in}rrrrrrr@{}}
\toprule
 & & & \multicolumn{3}{c}{Equal FLOPs (\%)} & \multicolumn{3}{c}{Same tokens (\%)} \\
\cmidrule(lr){4-6}\cmidrule(l){7-9}
Corpus & Domain & Tokens (M) & 150M & 250M & 500M & 150M & 250M & 500M \\
\midrule
WikiText-103 & \raggedright encyclopedic (Wikipedia) & 0.28 & $-$3.40 & $-$2.43 & $-$0.82 & $-$5.51 & $-$4.74 & $-$3.60 \\
C4 & \raggedright web text & 173.67 & $-$2.01 & $-$1.48 & $-$0.64 & $-$3.64 & $-$3.09 & $-$2.27 \\
GSM8K & \raggedright grade-school math word problems & 0.21 & $-$5.55 & $-$7.39 & $-$2.22 & $-$6.43 & $-$7.66 & $-$4.16 \\
DeepMind Mathematics & \raggedright synthetic math & 22.00 & $-$3.76 & $-$3.22 & $+$0.15 & $-$3.05 & $-$2.45 & $-$1.25 \\
HumanEval & \raggedright Python code & 0.08 & $-$1.53 & $-$0.56 & $+$1.49 & $-$3.76 & $-$1.41 & $-$0.67 \\
CodeSearchNet (Python) & \raggedright Python code & 13.19 & $-$4.39 & $-$1.96 & $+$0.33 & $-$5.81 & $-$2.77 & $-$1.75 \\
arXiv & \raggedright scientific papers & 56.34 & $-$6.48 & $-$5.17 & $-$3.40 & $-$7.80 & $-$7.17 & $-$5.08 \\
CNN/DailyMail & \raggedright news & 10.66 & $-$3.34 & $-$2.29 & $-$1.26 & $-$5.32 & $-$4.15 & $-$3.00 \\
ECHR & \raggedright legal (European Court of Human Rights) & 20.55 & $-$1.93 & $-$1.58 & $-$0.53 & $-$3.62 & $-$3.11 & $-$2.18 \\
PubMedQA & \raggedright biomedical abstracts / QA & 0.38 & $-$2.16 & $-$1.64 & $-$0.65 & $-$4.14 & $-$3.33 & $-$2.37 \\
XQuAD & \raggedright multilingual Wikipedia QA (12 languages) & 10.55 & $+$0.23 & $+$0.18 & $+$1.13 & $-$1.60 & $-$1.46 & $-$0.95 \\
\midrule
\textbf{OOD mean} & mean loss over the 11 corpora & 307.91 & $-$3.14 & $-$2.53 & $-$0.60 & $-$4.63 & $-$3.78 & $-$2.49 \\
ID (FineWeb-Edu) & held-out training distribution & 250.00 & $-$1.29 & $-$0.80 & $-$0.01 & $-$3.00 & $-$2.50 & $-$1.77 \\
\bottomrule
\end{tabular}
\end{table*}

\paragraph{Results by corpus.}
At equal tokens, the mixture improves every corpus at every size (\cref{tab:ood_domains}).
At equal FLOPs, it improves 10 of the 11 corpora at 150M and at 250M, and 7 at 500M (\cref{fig:ood_domains}).
The largest gains are on arXiv and GSM8K, at every size.
XQuAD is the one corpus that gets slightly worse at equal FLOPs at every size, by 0.23\%, 0.18\% and 1.13\%.
At 500M, DeepMind Mathematics and the two Python corpora also turn worse, HumanEval the most, by 1.49\%.

\paragraph{Calibration and temperature.}
This paragraph gives the details of the temperature test in \cref{sec:analysis-hedging}.
Averaging two distributions spreads probability, which helps on text where a model is overconfident, as ensembles do under distribution shift \citep{lakshminarayanan2017simple}, and the mixture is indeed less overconfident out of distribution.
Its OOD loss exceeds its predictive entropy by 0.026, 0.006 and 0.025 nats at the three sizes, against 0.043, 0.036 and 0.051 nats for the equal-FLOP plain model.

A temperature, however, does not close the gap (\cref{tab:temperature}).
We rescale each model's next-token distribution as $\log p_T = \log\softmax(\log p / T)$, over a grid of 16 temperatures from 0.70 to 1.60.
Each model's best ID temperature is chosen on 20.48M held-out FineWeb-Edu tokens.
All 27 models we compare have their best ID temperature at 1.00, so tuning $T$ on ID text changes nothing.
An oracle that fits $T$ on half of each OOD corpus's documents and scores the other half moves the mixture's equal-FLOP OOD advantage by at most 0.05 points.
The OOD gain is therefore not a global calibration effect.
The $T = 1$ entries of \cref{tab:temperature} are recomputed from the temperature scan and can differ from the main results in the second decimal.

\begin{table*}[!htbp]
\centering
\caption{\textbf{Temperature does not explain the OOD gain.} The mixture's OOD perplexity change vs.\ plain ($K{=}2$, mean over $L$) with no rescaling ($T{=}1$), with each model's best ID temperature, and with an oracle temperature fitted per OOD corpus.}
\label{tab:temperature}
\footnotesize
\setlength{\tabcolsep}{5pt}
\begin{tabular}{@{}lcrrrrrr@{}}
\toprule
 & Best & \multicolumn{3}{c}{Equal FLOPs (\%)} & \multicolumn{3}{c}{Same tokens (\%)} \\
\cmidrule(lr){3-5}\cmidrule(l){6-8}
Model & ID $T$ & $T{=}1$ & ID-tuned & Oracle & $T{=}1$ & ID-tuned & Oracle \\
\midrule
150M & 1.00 & $-$3.15 & $-$3.15 & $-$3.16 & $-$4.63 & $-$4.63 & $-$4.62 \\
250M & 1.00 & $-$2.53 & $-$2.53 & $-$2.58 & $-$3.79 & $-$3.79 & $-$3.84 \\
500M & 1.00 & $-$0.60 & $-$0.60 & $-$0.63 & $-$2.49 & $-$2.49 & $-$2.51 \\
\bottomrule
\end{tabular}
\end{table*}

\newpage
\section{Downstream Accuracy}
\label{app:accuracy}

\paragraph{Scoring.}
All benchmarks run in lm-evaluation-harness 0.4.12 \citep{gao2023framework}, using the model's final log-probabilities, which for a mixture are $\log \pmix$.
Each answer is scored by the summed log-probability of a space followed by the answer, given the query.
Accuracy (acc) picks the answer with the highest summed log-likelihood.
Normalized accuracy (acc\_norm) first divides each answer's log-likelihood by its length in characters.
Inputs are left-truncated to the 1,024-token context.
By a character-count estimate, this affects 0.8\% of RACE and 0.7\% of CBT requests, and no LAMBADA or HellaSwag request.
Loosely following GPT-3's task categories \citep{brown2020language}, we group the benchmarks into language modelling and cloze tasks and knowledge and reasoning question answering, which here covers common-sense reasoning and reading comprehension, and report the unweighted mean of the five accuracies in each group.

\paragraph{Language modelling and cloze.}
\begin{itemize}
  \item \emph{LAMBADA} \citep{paperno2016lambada}, OpenAI version: 5,153 test passages. The model must produce the passage's last word, and a passage counts as correct only if every token of that word is the greedy prediction. Chance is about zero.
  \item \emph{CBT} \citep{hill2016goldilocks}, common nouns: 2,500 test questions. Each of 10 candidate nouns is filled into the 21st sentence of a children's story, and the completed sentence is scored after the first 20 sentences. Metric acc; chance 10\%.
  \item \emph{HellaSwag} \citep{zellers2019hellaswag}: 10,042 validation contexts with 4 endings. Metric acc\_norm; chance 25\%.
  \item \emph{BLiMP} \citep{warstadt2020blimp}: 67 sets of 1,000 minimal pairs; the grammatical sentence must receive the higher likelihood. Metric acc; chance 50\%.
  \item \emph{SWAG} \citep{zellers2018swag}: 20,006 validation contexts with 4 endings. Metric acc\_norm; chance 25\%.
\end{itemize}

\paragraph{Knowledge and reasoning QA.}
\begin{itemize}
  \item \emph{ARC-Easy} \citep{clark2018think}: 2,376 test questions in the format ``Question: \dots\ Answer:'', almost all with 4 options. Metric acc\_norm; chance 25\%.
  \item \emph{PIQA} \citep{bisk2020piqa}: 1,838 validation goals with 2 solutions. Metric acc\_norm; chance 50\%.
  \item \emph{Social IQa} \citep{sap2019social}: 1,954 validation questions with 3 answers. Metric acc; chance 33.3\%.
  \item \emph{RACE} \citep{lai2017race}, high-school split: 1,045 test articles. In the harness's format, the article and its earlier questions with their answers precede the last question, which has 4 options. Metric acc; chance 25\%.
  \item \emph{OpenBookQA} \citep{mihaylov2018suit}: 500 test questions with 4 choices, preceded by 5 fixed demonstrations, the first five training questions with their answers. Metric acc\_norm; chance 25\%.
\end{itemize}
All benchmarks are zero-shot except OpenBookQA.

\paragraph{Distance from chance.}
After 10B tokens, our plain models are on average 31.9 points above chance on the language-modelling and cloze group, but only 9.6 points above chance on the QA group.
On Social IQa, RACE and OpenBookQA they are on average only 3.6, 4.3 and 5.0 points above chance.
At this scale, QA accuracy has little room to move and is noisy; with 500 questions, one OpenBookQA question is worth 0.2 points.
\Crefrange{tab:acc_abs}{tab:acc_abs_500mdeep} give every absolute accuracy.

\begin{table*}[!htbp]
\centering
\caption{\textbf{Absolute accuracy (\%), 150M.} For each $L$: the plain model at 10B tokens, then for each $K$ the FLOP-matched plain model and the mixture (training tokens in parentheses). Bold: the better of these two. \emph{Avg}: group mean.}
\label{tab:acc_abs}
\footnotesize
\setlength{\tabcolsep}{3.0pt}
\begin{tabular}{@{}cclrrrrrrrrrrrr@{}}
\toprule
 & & & \multicolumn{6}{c}{Language modelling \& cloze} & \multicolumn{6}{c}{Knowledge \& reasoning QA} \\
\cmidrule(lr){4-9}\cmidrule(l){10-15}
$L$ & $K$ & Model (tokens) & LAMBADA & CBT & HellaSwag & BLiMP & SWAG & Avg & ARC-E & PIQA & SIQA & RACE & OBQA & Avg \\
\midrule
 & & Chance & 0.00 & 10.00 & 25.00 & 50.00 & 25.00 & 22.00 & 25.02 & 50.00 & 33.33 & 25.00 & 25.00 & 31.67 \\
\midrule
2 & -- & Plain (10.00B) & 19.21 & 78.00 & 29.28 & 77.49 & 44.16 & 49.63 & 44.44 & 60.34 & 36.18 & 28.04 & 28.60 & 39.52 \\
 & 2 & Plain (14.00B) & 19.58 & 78.52 & 29.56 & 77.40 & 44.64 & 49.94 & 44.32 & 60.55 & 36.08 & \textbf{\boldmath 29.00} & \textbf{\boldmath 29.00} & \textbf{\boldmath 39.79} \\
 & 2 & Mixture & \textbf{\boldmath 22.51} & \textbf{\boldmath 79.80} & \textbf{\boldmath 29.87} & \textbf{\boldmath 78.31} & \textbf{\boldmath 45.09} & \textbf{\boldmath 51.12} & \textbf{\boldmath 45.12} & \textbf{\boldmath 61.15} & \textbf{\boldmath 36.69} & 27.75 & 27.00 & 39.54 \\
 & 3 & Plain (18.04B) & 19.12 & 78.72 & 29.78 & 77.41 & 45.16 & 50.04 & \textbf{\boldmath 45.29} & 60.99 & 35.98 & \textbf{\boldmath 29.09} & \textbf{\boldmath 28.00} & \textbf{\boldmath 39.87} \\
 & 3 & Mixture & \textbf{\boldmath 22.53} & \textbf{\boldmath 80.24} & \textbf{\boldmath 30.35} & \textbf{\boldmath 78.26} & \textbf{\boldmath 45.22} & \textbf{\boldmath 51.32} & 44.65 & \textbf{\boldmath 62.13} & \textbf{\boldmath 36.34} & 27.75 & 27.60 & 39.69 \\
 & 4 & Plain (22.22B) & 19.29 & 78.72 & 29.98 & 78.09 & 45.23 & 50.26 & 45.12 & 60.66 & 35.98 & \textbf{\boldmath 28.90} & \textbf{\boldmath 27.80} & 39.69 \\
 & 4 & Mixture & \textbf{\boldmath 22.96} & \textbf{\boldmath 80.48} & \textbf{\boldmath 30.58} & \textbf{\boldmath 78.75} & \textbf{\boldmath 45.49} & \textbf{\boldmath 51.65} & \textbf{\boldmath 45.71} & \textbf{\boldmath 61.43} & \textbf{\boldmath 36.75} & 27.94 & 26.80 & \textbf{\boldmath 39.72} \\
\midrule
3 & -- & Plain (10.00B) & 21.29 & 79.72 & 30.03 & 78.49 & 45.33 & 50.97 & 46.55 & 59.90 & 36.49 & 27.75 & 27.60 & 39.66 \\
 & 2 & Plain (12.78B) & 20.92 & 80.24 & 30.02 & \textbf{\boldmath 78.85} & 45.77 & 51.16 & \textbf{\boldmath 47.73} & 60.28 & 36.23 & 27.85 & \textbf{\boldmath 29.20} & \textbf{\boldmath 40.26} \\
 & 2 & Mixture & \textbf{\boldmath 23.69} & \textbf{\boldmath 80.52} & \textbf{\boldmath 30.33} & 78.80 & \textbf{\boldmath 45.93} & \textbf{\boldmath 51.86} & 46.80 & \textbf{\boldmath 60.39} & \textbf{\boldmath 36.49} & \textbf{\boldmath 28.04} & 28.40 & 40.02 \\
 & 3 & Plain (15.54B) & 22.12 & 80.68 & 30.27 & 79.13 & 45.95 & 51.63 & 46.72 & 59.90 & 36.80 & 28.04 & \textbf{\boldmath 29.20} & 40.13 \\
 & 3 & Mixture & \textbf{\boldmath 23.81} & \textbf{\boldmath 80.72} & \textbf{\boldmath 30.49} & 79.13 & 45.95 & \textbf{\boldmath 52.02} & \textbf{\boldmath 47.10} & \textbf{\boldmath 60.61} & \textbf{\boldmath 37.00} & \textbf{\boldmath 28.33} & 27.60 & 40.13 \\
 & 4 & Plain (18.15B) & 22.30 & 80.76 & 30.66 & 79.03 & 46.24 & 51.80 & 46.76 & 60.50 & 36.85 & 27.27 & \textbf{\boldmath 27.60} & 39.80 \\
 & 4 & Mixture & \textbf{\boldmath 24.18} & \textbf{\boldmath 81.92} & \textbf{\boldmath 30.76} & \textbf{\boldmath 79.41} & \textbf{\boldmath 46.42} & \textbf{\boldmath 52.54} & \textbf{\boldmath 47.39} & \textbf{\boldmath 60.94} & \textbf{\boldmath 36.90} & \textbf{\boldmath 28.42} & 26.40 & \textbf{\boldmath 40.01} \\
\midrule
4 & -- & Plain (10.00B) & 21.29 & 80.48 & 30.29 & 79.95 & 45.62 & 51.53 & 45.33 & 61.43 & 36.54 & 29.67 & 29.80 & 40.55 \\
 & 2 & Plain (12.00B) & 20.80 & 80.20 & 30.49 & 79.92 & 45.83 & 51.45 & 45.16 & 61.53 & 36.28 & 28.80 & \textbf{\boldmath 30.20} & 40.40 \\
 & 2 & Mixture & \textbf{\boldmath 24.74} & \textbf{\boldmath 81.44} & \textbf{\boldmath 30.63} & \textbf{\boldmath 80.25} & \textbf{\boldmath 46.13} & \textbf{\boldmath 52.64} & \textbf{\boldmath 45.20} & \textbf{\boldmath 61.81} & 36.28 & \textbf{\boldmath 30.33} & 30.00 & \textbf{\boldmath 40.73} \\
 & 3 & Plain (14.00B) & 22.08 & 80.60 & 30.49 & 80.13 & 46.17 & 51.89 & 45.33 & \textbf{\boldmath 62.40} & 36.39 & 28.42 & \textbf{\boldmath 30.60} & 40.63 \\
 & 3 & Mixture & \textbf{\boldmath 24.57} & \textbf{\boldmath 81.68} & \textbf{\boldmath 30.93} & \textbf{\boldmath 80.36} & \textbf{\boldmath 46.34} & \textbf{\boldmath 52.78} & \textbf{\boldmath 45.92} & 61.53 & \textbf{\boldmath 36.75} & \textbf{\boldmath 29.28} & 30.20 & \textbf{\boldmath 40.74} \\
 & 4 & Plain (16.11B) & 22.51 & 80.48 & 30.68 & 80.41 & 46.38 & 52.09 & 44.95 & \textbf{\boldmath 61.97} & 36.49 & 29.38 & \textbf{\boldmath 30.20} & 40.60 \\
 & 4 & Mixture & \textbf{\boldmath 24.74} & \textbf{\boldmath 81.80} & \textbf{\boldmath 31.19} & \textbf{\boldmath 80.52} & \textbf{\boldmath 46.42} & \textbf{\boldmath 52.94} & \textbf{\boldmath 45.83} & 61.32 & \textbf{\boldmath 36.75} & \textbf{\boldmath 29.95} & 30.00 & \textbf{\boldmath 40.77} \\
\bottomrule
\end{tabular}
\end{table*}

\begin{table*}[!htbp]
\centering
\caption{Absolute accuracy (\%) on the 10 benchmarks, 250M; layout as in Table~\ref{tab:acc_abs}.}
\label{tab:acc_abs_250mdeep}
\footnotesize
\setlength{\tabcolsep}{3.0pt}
\begin{tabular}{@{}cclrrrrrrrrrrrr@{}}
\toprule
 & & & \multicolumn{6}{c}{Language modelling \& cloze} & \multicolumn{6}{c}{Knowledge \& reasoning QA} \\
\cmidrule(lr){4-9}\cmidrule(l){10-15}
$L$ & $K$ & Model (tokens) & LAMBADA & CBT & HellaSwag & BLiMP & SWAG & Avg & ARC-E & PIQA & SIQA & RACE & OBQA & Avg \\
\midrule
 & & Chance & 0.00 & 10.00 & 25.00 & 50.00 & 25.00 & 22.00 & 25.02 & 50.00 & 33.33 & 25.00 & 25.00 & 31.67 \\
\midrule
2 & -- & Plain (10.00B) & 23.93 & 82.80 & 31.77 & 80.18 & 47.74 & 53.28 & 46.46 & 62.19 & 37.21 & 29.86 & 29.60 & 41.06 \\
 & 2 & Plain (14.00B) & 23.31 & 82.96 & 32.09 & 80.44 & 48.07 & 53.37 & \textbf{\boldmath 46.59} & \textbf{\boldmath 62.79} & 36.59 & \textbf{\boldmath 29.09} & 29.80 & \textbf{\boldmath 40.97} \\
 & 2 & Mixture & \textbf{\boldmath 25.77} & \textbf{\boldmath 84.00} & \textbf{\boldmath 32.17} & \textbf{\boldmath 81.17} & \textbf{\boldmath 48.34} & \textbf{\boldmath 54.29} & 46.42 & 62.24 & \textbf{\boldmath 37.15} & 28.61 & 29.80 & 40.85 \\
 & 3 & Plain (18.01B) & 23.79 & 83.76 & 32.31 & 81.08 & 48.55 & 53.90 & 46.59 & \textbf{\boldmath 63.55} & 37.21 & 29.28 & \textbf{\boldmath 30.00} & \textbf{\boldmath 41.33} \\
 & 3 & Mixture & \textbf{\boldmath 26.37} & \textbf{\boldmath 84.56} & \textbf{\boldmath 32.49} & \textbf{\boldmath 81.23} & \textbf{\boldmath 48.56} & \textbf{\boldmath 54.64} & \textbf{\boldmath 47.01} & 62.68 & \textbf{\boldmath 37.26} & 29.28 & 29.60 & 41.17 \\
 & 4 & Plain (22.15B) & 24.01 & 84.32 & 32.69 & 80.59 & 48.93 & 54.11 & \textbf{\boldmath 47.05} & \textbf{\boldmath 63.98} & \textbf{\boldmath 36.49} & 29.47 & 29.80 & \textbf{\boldmath 41.36} \\
 & 4 & Mixture & \textbf{\boldmath 26.14} & \textbf{\boldmath 84.40} & \textbf{\boldmath 32.89} & \textbf{\boldmath 81.69} & \textbf{\boldmath 48.98} & \textbf{\boldmath 54.82} & 46.51 & 62.30 & 36.34 & \textbf{\boldmath 30.33} & 29.80 & 41.05 \\
\midrule
3 & -- & Plain (10.00B) & 24.45 & 83.92 & 32.35 & 79.79 & 48.50 & 53.80 & 45.66 & 61.53 & 35.77 & 29.47 & 30.20 & 40.53 \\
 & 2 & Plain (12.67B) & 25.77 & 84.16 & 32.75 & 80.17 & 48.86 & 54.34 & \textbf{\boldmath 46.42} & 61.70 & \textbf{\boldmath 36.28} & 29.57 & 29.00 & 40.59 \\
 & 2 & Mixture & \textbf{\boldmath 26.74} & \textbf{\boldmath 84.44} & \textbf{\boldmath 33.00} & 80.17 & \textbf{\boldmath 48.97} & \textbf{\boldmath 54.66} & 45.75 & \textbf{\boldmath 62.89} & 36.13 & \textbf{\boldmath 30.14} & \textbf{\boldmath 30.20} & \textbf{\boldmath 41.02} \\
 & 3 & Plain (15.34B) & 23.91 & 84.28 & 32.98 & 80.32 & \textbf{\boldmath 49.17} & 54.13 & \textbf{\boldmath 46.84} & 61.59 & \textbf{\boldmath 36.34} & \textbf{\boldmath 29.28} & \textbf{\boldmath 29.60} & \textbf{\boldmath 40.73} \\
 & 3 & Mixture & \textbf{\boldmath 26.94} & \textbf{\boldmath 84.36} & \textbf{\boldmath 33.17} & \textbf{\boldmath 80.50} & 49.02 & \textbf{\boldmath 54.80} & 46.63 & \textbf{\boldmath 62.35} & 36.23 & 29.19 & 29.20 & 40.72 \\
 & 4 & Plain (18.10B) & 24.94 & 84.48 & 33.19 & 80.51 & \textbf{\boldmath 49.53} & 54.53 & \textbf{\boldmath 47.14} & \textbf{\boldmath 62.13} & 36.23 & 29.95 & 30.60 & 41.21 \\
 & 4 & Mixture & \textbf{\boldmath 26.26} & \textbf{\boldmath 85.12} & \textbf{\boldmath 33.39} & \textbf{\boldmath 80.66} & 49.27 & \textbf{\boldmath 54.94} & 46.55 & 61.81 & \textbf{\boldmath 36.90} & \textbf{\boldmath 30.53} & \textbf{\boldmath 30.80} & \textbf{\boldmath 41.32} \\
\midrule
4 & -- & Plain (10.00B) & 25.58 & 83.88 & 32.83 & 80.85 & 48.89 & 54.41 & 46.84 & 62.57 & 36.39 & 30.14 & 31.00 & 41.39 \\
 & 2 & Plain (12.00B) & 25.17 & 83.60 & 33.05 & \textbf{\boldmath 80.98} & 49.25 & 54.41 & \textbf{\boldmath 46.97} & \textbf{\boldmath 62.62} & \textbf{\boldmath 36.90} & 29.47 & \textbf{\boldmath 31.20} & \textbf{\boldmath 41.43} \\
 & 2 & Mixture & \textbf{\boldmath 27.50} & \textbf{\boldmath 84.40} & 33.05 & 80.84 & \textbf{\boldmath 49.43} & \textbf{\boldmath 55.04} & 46.59 & 62.40 & 36.75 & \textbf{\boldmath 30.05} & 29.80 & 41.12 \\
 & 3 & Plain (14.00B) & 25.05 & 84.28 & 33.09 & 80.96 & \textbf{\boldmath 49.35} & 54.55 & \textbf{\boldmath 47.14} & \textbf{\boldmath 62.24} & 36.23 & 29.95 & 30.80 & 41.27 \\
 & 3 & Mixture & \textbf{\boldmath 27.75} & \textbf{\boldmath 84.80} & \textbf{\boldmath 33.34} & \textbf{\boldmath 81.07} & 49.23 & \textbf{\boldmath 55.24} & 46.97 & 62.02 & \textbf{\boldmath 36.64} & \textbf{\boldmath 30.14} & \textbf{\boldmath 31.80} & \textbf{\boldmath 41.52} \\
 & 4 & Plain (16.07B) & 25.62 & 84.48 & 33.19 & \textbf{\boldmath 81.24} & \textbf{\boldmath 49.72} & 54.85 & 47.47 & \textbf{\boldmath 62.35} & \textbf{\boldmath 36.39} & \textbf{\boldmath 30.53} & \textbf{\boldmath 31.40} & \textbf{\boldmath 41.63} \\
 & 4 & Mixture & \textbf{\boldmath 27.77} & \textbf{\boldmath 85.20} & \textbf{\boldmath 33.52} & 81.11 & 49.61 & \textbf{\boldmath 55.44} & 47.47 & 61.97 & 36.13 & 29.38 & 31.00 & 41.19 \\
\bottomrule
\end{tabular}
\end{table*}

\begin{table*}[!htbp]
\centering
\caption{Absolute accuracy (\%) on the 10 benchmarks, 500M; layout as in Table~\ref{tab:acc_abs}.}
\label{tab:acc_abs_500mdeep}
\footnotesize
\setlength{\tabcolsep}{3.0pt}
\begin{tabular}{@{}cclrrrrrrrrrrrr@{}}
\toprule
 & & & \multicolumn{6}{c}{Language modelling \& cloze} & \multicolumn{6}{c}{Knowledge \& reasoning QA} \\
\cmidrule(lr){4-9}\cmidrule(l){10-15}
$L$ & $K$ & Model (tokens) & LAMBADA & CBT & HellaSwag & BLiMP & SWAG & Avg & ARC-E & PIQA & SIQA & RACE & OBQA & Avg \\
\midrule
 & & Chance & 0.00 & 10.00 & 25.00 & 50.00 & 25.00 & 22.00 & 25.02 & 50.00 & 33.33 & 25.00 & 25.00 & 31.67 \\
\midrule
2 & -- & Plain (10.00B) & 28.99 & 86.92 & 35.63 & 81.00 & 51.87 & 56.88 & 51.05 & 65.51 & 37.51 & 29.09 & 30.60 & 42.75 \\
 & 2 & Plain (14.00B) & 28.27 & 87.04 & 36.08 & 81.24 & 52.18 & 56.96 & \textbf{\boldmath 51.39} & \textbf{\boldmath 65.23} & \textbf{\boldmath 37.56} & \textbf{\boldmath 30.05} & \textbf{\boldmath 30.40} & \textbf{\boldmath 42.93} \\
 & 2 & Mixture & \textbf{\boldmath 30.23} & \textbf{\boldmath 87.12} & \textbf{\boldmath 36.51} & \textbf{\boldmath 81.32} & \textbf{\boldmath 52.82} & \textbf{\boldmath 57.60} & 50.34 & 64.64 & 36.80 & 29.57 & 29.80 & 42.23 \\
 & 3 & Plain (18.01B) & 28.74 & 87.40 & 36.86 & 81.22 & \textbf{\boldmath 53.03} & 57.45 & 51.26 & \textbf{\boldmath 65.13} & \textbf{\boldmath 38.02} & \textbf{\boldmath 29.57} & \textbf{\boldmath 29.80} & \textbf{\boldmath 42.76} \\
 & 3 & Mixture & \textbf{\boldmath 30.72} & \textbf{\boldmath 87.56} & \textbf{\boldmath 37.06} & \textbf{\boldmath 81.33} & 52.96 & \textbf{\boldmath 57.93} & \textbf{\boldmath 51.81} & 64.42 & 37.46 & 29.47 & 27.80 & 42.19 \\
 & 4 & Plain (22.07B) & 29.15 & \textbf{\boldmath 87.48} & \textbf{\boldmath 37.21} & 81.13 & 53.23 & 57.64 & 50.84 & 65.18 & \textbf{\boldmath 38.38} & 29.09 & 29.40 & 42.58 \\
 & 4 & Mixture & \textbf{\boldmath 30.74} & 87.28 & 37.18 & \textbf{\boldmath 81.49} & \textbf{\boldmath 53.25} & \textbf{\boldmath 57.99} & \textbf{\boldmath 52.06} & \textbf{\boldmath 65.23} & 37.72 & \textbf{\boldmath 29.67} & \textbf{\boldmath 29.60} & \textbf{\boldmath 42.86} \\
\midrule
3 & -- & Plain (10.00B) & 27.77 & 86.56 & 36.28 & 81.65 & 52.39 & 56.93 & 50.76 & 65.18 & 37.31 & 30.24 & 32.40 & 43.18 \\
 & 2 & Plain (12.67B) & 28.55 & \textbf{\boldmath 87.12} & 36.90 & 81.91 & 52.69 & 57.43 & \textbf{\boldmath 51.64} & \textbf{\boldmath 65.83} & 37.77 & \textbf{\boldmath 30.33} & 31.80 & 43.48 \\
 & 2 & Mixture & \textbf{\boldmath 30.20} & 87.04 & 36.90 & \textbf{\boldmath 81.97} & \textbf{\boldmath 52.76} & \textbf{\boldmath 57.77} & 50.80 & 65.61 & \textbf{\boldmath 38.18} & 29.76 & \textbf{\boldmath 33.60} & \textbf{\boldmath 43.59} \\
 & 3 & Plain (15.34B) & 27.73 & 86.76 & \textbf{\boldmath 37.28} & \textbf{\boldmath 82.21} & \textbf{\boldmath 53.23} & 57.44 & 50.76 & \textbf{\boldmath 66.00} & 37.77 & 30.72 & 31.60 & 43.37 \\
 & 3 & Mixture & \textbf{\boldmath 30.08} & \textbf{\boldmath 87.00} & 37.10 & 81.88 & 52.81 & \textbf{\boldmath 57.78} & \textbf{\boldmath 51.18} & 65.51 & \textbf{\boldmath 37.82} & \textbf{\boldmath 31.10} & \textbf{\boldmath 32.60} & \textbf{\boldmath 43.64} \\
 & 4 & Plain (18.05B) & 27.36 & 87.24 & \textbf{\boldmath 37.69} & \textbf{\boldmath 81.87} & \textbf{\boldmath 53.52} & 57.54 & 51.18 & \textbf{\boldmath 66.49} & 38.02 & \textbf{\boldmath 30.72} & 31.80 & 43.64 \\
 & 4 & Mixture & \textbf{\boldmath 30.74} & \textbf{\boldmath 87.56} & 37.13 & 81.63 & 53.08 & \textbf{\boldmath 58.03} & \textbf{\boldmath 51.47} & 65.56 & \textbf{\boldmath 38.13} & 30.33 & \textbf{\boldmath 33.80} & \textbf{\boldmath 43.86} \\
\midrule
4 & -- & Plain (10.00B) & 28.53 & 86.40 & 36.74 & 81.78 & 53.01 & 57.29 & 51.26 & 64.69 & 38.84 & 29.57 & 30.60 & 42.99 \\
 & 2 & Plain (12.00B) & 28.68 & \textbf{\boldmath 86.80} & 37.07 & \textbf{\boldmath 81.84} & \textbf{\boldmath 53.46} & 57.57 & 50.84 & \textbf{\boldmath 65.18} & \textbf{\boldmath 38.54} & \textbf{\boldmath 29.57} & 30.80 & \textbf{\boldmath 42.99} \\
 & 2 & Mixture & \textbf{\boldmath 31.07} & 86.56 & \textbf{\boldmath 37.44} & 81.80 & 53.29 & \textbf{\boldmath 58.03} & \textbf{\boldmath 51.14} & 64.58 & 38.38 & 29.09 & \textbf{\boldmath 31.40} & 42.92 \\
 & 3 & Plain (14.00B) & 28.29 & \textbf{\boldmath 86.60} & 37.27 & \textbf{\boldmath 81.98} & \textbf{\boldmath 53.45} & 57.52 & \textbf{\boldmath 50.84} & 64.74 & \textbf{\boldmath 39.00} & \textbf{\boldmath 29.95} & 30.20 & \textbf{\boldmath 42.95} \\
 & 3 & Mixture & \textbf{\boldmath 30.80} & 86.52 & \textbf{\boldmath 37.36} & 81.91 & 53.32 & \textbf{\boldmath 57.98} & 50.76 & 64.74 & 37.72 & 28.90 & \textbf{\boldmath 30.40} & 42.50 \\
 & 4 & Plain (16.04B) & 27.61 & \textbf{\boldmath 87.32} & \textbf{\boldmath 38.05} & 81.69 & \textbf{\boldmath 53.82} & 57.70 & 51.30 & \textbf{\boldmath 65.45} & \textbf{\boldmath 38.28} & \textbf{\boldmath 30.33} & 31.00 & \textbf{\boldmath 43.27} \\
 & 4 & Mixture & \textbf{\boldmath 31.15} & 87.12 & 37.48 & \textbf{\boldmath 82.09} & 53.47 & \textbf{\boldmath 58.26} & \textbf{\boldmath 51.73} & 64.96 & 37.82 & 29.19 & \textbf{\boldmath 31.20} & 42.98 \\
\bottomrule
\end{tabular}
\end{table*}

\begin{figure}[h]
  \centering
  \includegraphics{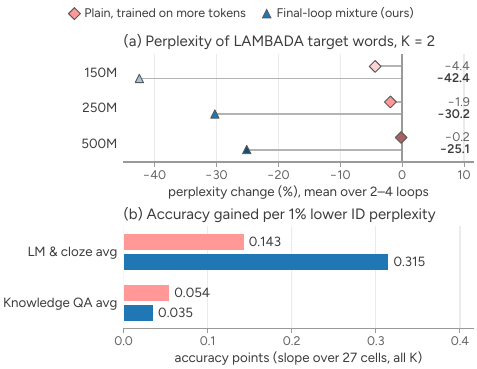}
  \caption{\textbf{The mixture's gains land on the hard words that cloze tasks score.}
  (a)~LAMBADA target-word perplexity change at equal FLOPs.
  (b)~Accuracy points per 1\% lower ID perplexity.
  Blue: mixture; light red: the plain model's own extra training.}
  \label{fig:accuracy}
\end{figure}

\paragraph{What more data buys.}
The equal-FLOP plain model sees 2.0B to 4.0B more tokens than the mixture at $K = 2$, and up to 12.2B more at $K = 4$.
Averaged over its three matched checkpoints and over loop counts, this extra training changes the language-modelling and cloze average by $+0.43$, $+0.41$ and $+0.44$ points at the three sizes, and the QA average by $+0.22$, $+0.18$ and $+0.13$ points, while lowering ID perplexity by about 3\%.
At $K = 2$, LAMBADA barely moves, by $-0.16$, $+0.10$ and $+0.07$ points ($+0.37$, $-0.03$ and $-0.16$ averaged over $K = 2$ to 4).
The mixture at equal FLOPs instead gains 3.21, 1.92 and 2.00 points on LAMBADA (\cref{tab:accuracy}).
\Cref{fig:accuracy}a shows the same contrast on the perplexity of the LAMBADA target words, computed at $K = 2$ for each model's 10B-token or FLOP-matched checkpoint.

A slope makes the contrast precise (\cref{fig:accuracy}b).
Fitted through the origin across all 27 cells, each 1\% of ID perplexity that the mixture gains at equal tokens comes with 0.315 points of language-modelling and cloze accuracy, against 0.143 points for each 1\% gained by extra plain training.
For QA the slopes are 0.035 and 0.054 points.
Without LAMBADA and CBT, the three remaining language-modelling tasks give 0.200 against 0.176.
The mixture's excess thus comes from the two tasks that score a specific word given a long context.
These are the rare, hard-to-predict tokens on which its per-token gains concentrate (\cref{fig:tokens,fig:tokens_more}).

\paragraph{Three and four branches.}
The pattern holds for every $K$.
At equal FLOPs, the language-modelling and cloze average and LAMBADA are both ahead in all 27 settings of size, loop count and $K$, while the QA average is ahead in 12 of 27.

\clearpage
\section{Additional Analyses}
\label{app:analysis}

\begin{figure*}[h]
\centering
\includegraphics[width=\textwidth]{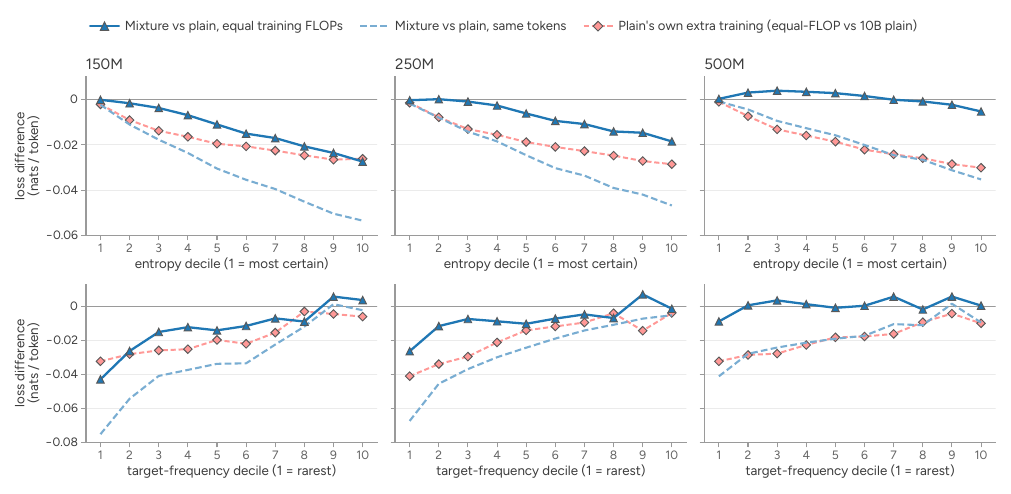}
\caption{\textbf{At every size, the gains concentrate on uncertain contexts and rare targets.}
Per-token loss change by decile of predictive entropy (top; 1 = most certain) and target frequency (bottom; 1 = rarest).
Negative = lower loss for the mixture (in the extra-training curve, for the longer-trained plain model).}
\label{fig:tokens_more}
\end{figure*}

\paragraph{Uncertain contexts and rare targets.}
\Cref{fig:tokens_more} groups held-out tokens by the two models' average predictive entropy and by how often the target token occurs in the first 1B training tokens.
In this figure and in \cref{fig:tokens}, deciles are formed separately for each pair of models on the first 2.1M evaluation tokens and then averaged over loop counts.
A group's contribution, as printed in \cref{fig:tokens}, is its summed loss difference divided by the number of all tokens, so the three groups add up to the mean difference.
At equal FLOPs, the mixture's advantage is largest on the most uncertain contexts and on the rarest targets, at every size.
Even at 500M, where its mean equal-FLOP ID gain is about zero, it still gains 0.009 nats per token on the rarest tenth of targets.
Extra plain training helps every group, with a flatter profile across target frequency.
The two profiles fit the accuracy results: LAMBADA and CBT score specific, often rare, words in context, which is where the mixture's gains sit.

\begin{figure*}[h]
\centering
\includegraphics[width=\textwidth]{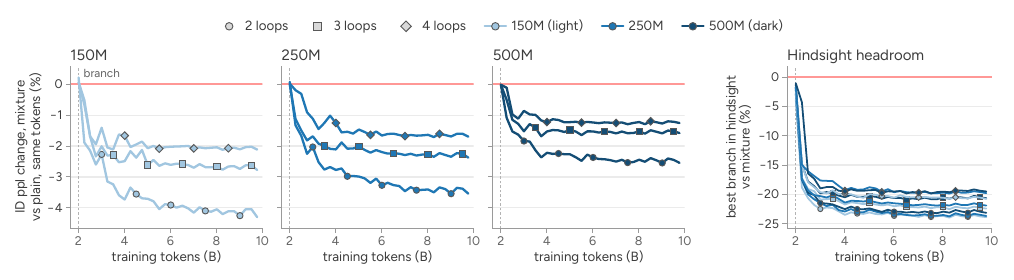}
\caption{\textbf{The same-token gain forms within 2--4B tokens of branching, then holds.}
ID perplexity change of the $K{=}2$ mixture vs.\ plain on the same tokens over training, one panel per size; right: hindsight headroom.
Negative = mixture better.}
\label{fig:dynamics}
\end{figure*}

\begin{figure}[t]
\centering
\includegraphics{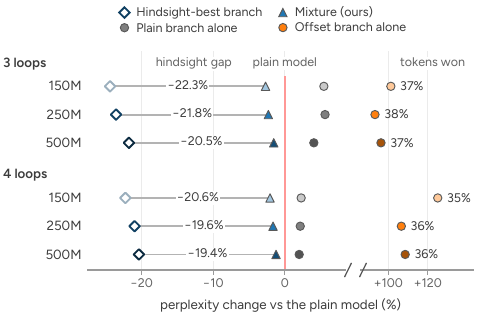}
\caption{\textbf{The branches become a generalist and a specialist.}
Perplexity change of each branch alone, the mixture and the hindsight-best branch vs.\ the plain model ($K{=}2$; broken axis).
Labels: hindsight-best vs.\ mixture, and the offset branch's share of wins.}
\label{fig:branches}
\end{figure}

\paragraph{What the branches learn.}
\Cref{fig:branches} scores each branch alone, the mixture, and the better branch for each token chosen in hindsight, on training-validation batches between 9.0B and 9.8B tokens.
At three and four loops the plain branch is the generalist, within 2--6\% of the plain model, and the offset branch is the specialist, 93--125\% worse alone but the better branch on about 36\% of tokens.
At two loops in the 150M and 250M models the roles swap, with the offset branch as the generalist and the plain branch as the specialist.
Averaged over two to four loops, the hindsight-best branch has 22.2\%, 21.6\% and 21.0\% lower perplexity than the mixture at the three sizes.
This is the gap of \cref{app:derivation} between the mixture's loss and the hindsight minimum, averaged over tokens.

\paragraph{Training dynamics.}
The same-token gain appears soon after branching and then holds (\cref{fig:dynamics}).
These curves come from training-validation evaluations every 250M tokens, in which both models score the same 8M held-out FineWeb-Edu tokens, so each point is a paired difference; their last points lie within 0.13 points of the 10B results of \cref{tab:main}.
Two billion tokens after the branch it has reached 76--99\% of its final value, and four billion tokens after the branch 94--101\%.
The branches separate even faster.
Half a billion tokens after the branch, the hindsight-best branch already has 16--21\% lower perplexity than the mixture, close to its final 19--24\%.
The mixture's 8B tokens of training are thus enough for its gain to settle.

\begin{figure*}[h]
\centering
\includegraphics[width=\textwidth]{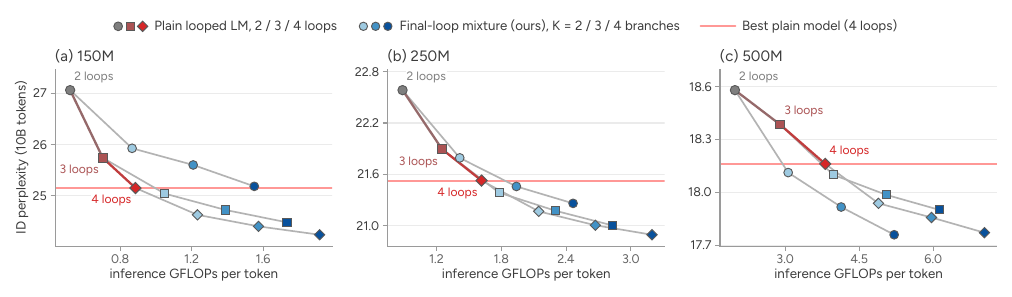}
\caption{\textbf{In inference FLOPs, branching overtakes adding loops as models get deeper.}
ID perplexity after 10B tokens against inference FLOPs per token: plain models with 2--4 loops (grey to red) and mixtures with $K = 2$--4 (blue).}
\label{fig:inference}
\end{figure*}

\paragraph{Inference cost.}
\Cref{fig:inference} plots ID perplexity against inference FLOPs per token for all 10B-token models.
At 150M, plain models with more loops beat the 2-loop mixtures at lower cost.
At 500M, the 2-loop mixture with $K = 2$ reaches perplexity 18.11, against 18.16 for the plain 4-loop model, with 20\% fewer inference FLOPs, and every mixture beats the best plain model.
This view compares models trained on the same tokens, not at equal training compute.
It also overstates the mixture's latency, since its branches run in parallel.

\begin{figure}[h]
\centering
\includegraphics{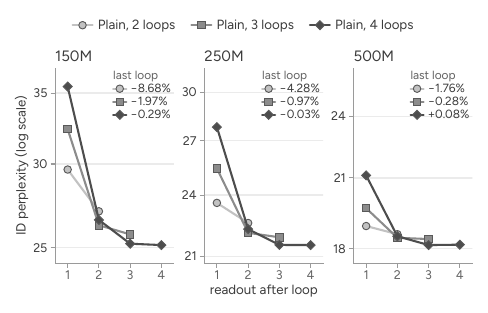}
\caption{\textbf{In deeper models the last loop adds little.}
ID perplexity of the readout after each loop, for plain models with 2, 3 and 4 loops trained on 10B tokens.
Inset: change from the last loop.}
\label{fig:loop_readouts}
\end{figure}

\paragraph{What the last loop adds.}
\Cref{fig:loop_readouts} reads out every loop of the plain models.
In deeper blocks the last loop changes the prediction less.
With three loops, it lowers ID perplexity by 1.97\% at 150M, 0.97\% at 250M and 0.28\% at 500M.
With four loops, the last loop of the deep models changes it by $-0.03\%$ and $+0.08\%$.
This step is not the gain from adding a loop, because an added loop also improves the earlier readouts: in every panel, the 4-loop model's readout after loop 3 is already below the 3-loop model's final readout.
Early readouts are worse in models with more loops, where the progressive loss weights them less.
This is consistent with the shrinking value of an extra loop in deeper models (\cref{sec:scaling}).
It also suggests why the mixture's equal-FLOP ID margin shrinks with depth: when the last loop barely changes the prediction, rerunning it from shifted states has less to work with.

\clearpage
\section{Random Perturbations Instead of Learned Offsets}
\label{app:naive}

Before the final-loop mixture, we tried a simpler idea: sample random perturbations of the latent state, and train on the best one, as in best-of-$K$ training of multiple hypotheses.
We report it because it explains our design.
The numbers in this section come from 350-step, single-seed pilots.
They are evidence about the mechanism, not about behaviour at scale.

\paragraph{Design.}
A controller in the style of GTS \citep{wang2026gts} produced a mean $\bm{\mu}(\h)$ and a spread $\bm{\sigma}(\h)$ for every coordinate of the state after the middle loop, from two small networks on $\RMSNorm(\h)$.
The spread started at 0.25 and had a soft floor at $e^{-2} \approx 0.135$.
At a random 10\% of positions, the anchors, the controller drew $K$ nudges $\bm{z}_i = \bm{\mu} + \bm{\sigma} \odot \bm{\epsilon}_i$, with $\bm{\epsilon}_i \sim \mathcal{N}(0, I)$.
Each nudged state $\h + \bm{z}_i$ reran the remaining loop at that position and was scored on the next token, giving losses $\ell_1, \dots, \ell_K$.

We compared three training objectives.
\emph{Best-of-$K$} is the hard minimum $\min_i \ell_i$ of multiple-choice learning \citep{guzmanrivera2012multiple}.
\emph{Soft} is $-\log \frac{1}{K}\sum_i e^{-\ell_i}$, its smooth form.
\emph{Mean} is the average loss $\frac{1}{K}\sum_i \ell_i$, a control.
At test time, the only usable predictor is the average of the $K$ nudged distributions, whose loss is the soft objective.

\paragraph{Pilot setup.}
The pilots used the 150M model with three loops, branched from its 1B-token checkpoint.
They trained for 350 steps of 16,384 tokens on one GPU, at a constant learning rate of $2 \times 10^{-4}$.
Only the controller was trained on these objectives; the language model kept training on its ordinary loss.
Validation used 4,080 anchors, and all losses below are in nats on the anchor's next token.

\paragraph{Hindsight gains exist.}
Before any training, with $\bm{\mu} = 0$ and $\sigma = 0.25$, the best of four random nudges beat the plain prediction by 0.145 nats, picked in hindsight with the true text.
A single random nudge was worse than the plain prediction by 0.021 nats.

\paragraph{But no usable predictor emerged.}
After training with $K = 4$, the average of the nudged predictions was worse than the plain prediction under every objective: by 0.085 nats for best-of-$K$, 0.0046 for soft and 0.0040 for mean.
Over the same training, best-of-$K$'s hindsight gain grew to 0.328 nats.
The objectives also moved the spread in different directions.
Best-of-$K$ inflated $\sigma$ from 0.25 to 0.66, and the nudges it trained on grew to about the size of the state.
Mean pushed 96\% of the coordinates of $\sigma$ onto the floor, and soft kept $\sigma$ near 0.20.
With $K = 16$, soft and mean did not improve, and best-of-$K$'s averaged prediction got worse, now by 0.124 nats.

\paragraph{Why it fails.}
A heuristic second-order calculation explains the pattern.
Let $C(\bm{s}) = -\log p(y \mid \bm{s})$ be the loss of the prediction made from state $\bm{s}$, with gradient $\bm{g}$ and Hessian $A$ at the shared mean, and let the nudges be isotropic with spread $\sigma$.
To leading order,
\begin{align*}
  \mathbb{E} \min_i \ell_i &\approx C - c_K\, \sigma \|\bm{g}\|, \\
  \mathbb{E}\, \tfrac{1}{K}\textstyle\sum_i \ell_i &\approx C + \tfrac{\sigma^2}{2} \operatorname{tr} A, \\
  \mathbb{E} \Big[-\log \tfrac{1}{K}\textstyle\sum_i e^{-\ell_i}\Big] &\approx C + \tfrac{\sigma^2}{2}\Big(\operatorname{tr} A - \big(1 - \tfrac{1}{K}\big)\|\bm{g}\|^2\Big),
\end{align*}
where $c_K$ is the expected maximum of $K$ standard normal variables, about 1.03 for $K = 4$.

Suppose the model's predictions are correct, so that $y$ is distributed as $p(\cdot \mid \bm{s})$.
Then $\mathbb{E}[\bm{g}\bm{g}^\top] = \mathbb{E}[A] = F$, the Fisher information of the state, and the averaged predictor costs $\frac{\sigma^2}{2K} \operatorname{tr} F \ge 0$.
Averaging random nudges can only smooth a prediction.
It helps only where the prediction is wrong, and only at second order in $\sigma$.
The hard minimum instead improves at first order with the spread itself, whether or not the spread produces a better predictor.
This is why best-of-$K$ training inflated $\sigma$: it optimizes an oracle that does not exist at test time.

The same assumption would leave no room for any method, so the calculation does not show that learned offsets work.
It shows that random nudges act only at second order.
A learned shift such as $\bm{\delta}_k(\h)$ changes the prediction at first order, and it can specialize through the responsibility gradient of \cref{app:derivation}.

\paragraph{The same lesson in the final runs.}
Frozen random offsets (\cref{app:controls}), a fixed random shift of the state mixed in by a learned gate, repeat this test at full scale, with $K = 2$, all weights trained and 8B tokens of training.
At three and four loops they keep only 6--8\% of our method's same-token ID gain at both 150M and 250M, and at equal FLOPs they lose to the plain model.
We therefore learn a fixed set of $K$ offsets instead of sampling random ones, and every branch is scored, and trained, on every token.

\section{The Mixture Loss as a Soft Best-of-\texorpdfstring{$K$}{K}}
\label{app:derivation}

Fix a position with next token $y$, let $\ell_k = -\log p_k(y)$ be branch $k$'s loss, and let $\bm{\pi} = \softmax(\bm{\eta})$ be the gate.
Because $\sum_k \pi_k p_k(y)$ lies between $\max_j \pi_j p_j(y)$ and $\max_k p_k(y)$,
\begin{equation}
  \min_k \ell_k \;\le\; \Lmix = -\log \textstyle\sum_k \pi_k e^{-\ell_k} \;\le\; \min_k \big(\ell_k - \log \pi_k\big) .
  \label{eq:bound}
\end{equation}
The lower bound is the hard best-of-$K$ loss, which picks the winner using $y$.
It is not the log-loss of any distribution, since $\sum_y \max_k p_k(y) > 1$ unless all branches agree.
With a uniform gate, the upper bound is $\min_k \ell_k + \log K$.
The gap $\Lmix - \min_k \ell_k$ is what an oracle that knew the best branch for each token would add; averaged over tokens, it is the hindsight headroom of \cref{fig:branches}.

With responsibilities $r_k = \pi_k p_k(y) / \pmix(y)$, the posterior over branches once $y$ is known, the gradient is
\begin{equation}
  \nabla \Lmix = \textstyle\sum_k r_k \nabla \ell_k + \sum_k (\pi_k - r_k) \nabla \eta_k ,
  \label{eq:grad}
\end{equation}
using $\partial p_k = p_k\, \partial \log p_k$ and $\partial(-\log \pi_k)/\partial \eta_j = \pi_j - [j = k]$.
Each branch trains on its own loss, weighted by its share of the true token's probability, and the gate moves its prior toward the posterior.
When one branch explains $y$ much better than the others, $\bm{r}$ is nearly one-hot and the update is the winner-takes-all update of best-of-$K$ training; unlike under the hard minimum, no branch is cut off from the gradient.

\end{document}